\documentclass[10pt]{article}

\usepackage[preprint]{tmlr} 
\usepackage{amsmath,amssymb,amsfonts}
\usepackage{booktabs}
\usepackage{enumitem}
\usepackage{float}
\usepackage{graphicx}
\usepackage{hyperref}
\usepackage{microtype}
\usepackage{placeins}
\usepackage{subcaption}
\usepackage{tikz}
\usetikzlibrary{arrows.meta, positioning, fit, backgrounds, calc}
\usepackage{xcolor}
\newcommand{\revblue}[1]{#1}
\newcommand{\newblue}[1]{#1}

\definecolor{inkDark}{HTML}{222222}
\definecolor{inkMuted}{HTML}{555555}
\definecolor{lineGrey}{HTML}{888888}
\definecolor{colGrey}{HTML}{ECEEEF}
\definecolor{colPruned}{HTML}{F7F8FA}
\definecolor{colPrelude}{HTML}{CFE2F3}
\definecolor{colCore}{HTML}{D9EAD3}
\definecolor{colCoda}{HTML}{FCE5CD}
\definecolor{colCodaFaint}{HTML}{FDF4EB}
\definecolor{colBridge}{HTML}{F4CCCC}
\definecolor{colAttn}{HTML}{E1D5E7}
\definecolor{colStep}{HTML}{FFF2CC}
\definecolor{busRed}{HTML}{8C4A4A}
\definecolor{barCore}{HTML}{93B88C}
\definecolor{barCoda}{HTML}{D99675}

\setlist[itemize]{itemsep=2pt, topsep=3pt, parsep=0pt, leftmargin=1.5em}
\setlist[enumerate]{itemsep=2pt, topsep=3pt, parsep=0pt, leftmargin=1.5em}

\title{Folding Pretrained Tabular Foundation Models}

\author{\name Abdoul Majid Ousseini Thiombiano \email \texttt{a\_oussei@live.concordia.ca} \\
\addr Department of Computer Science and Software Engineering \\
Concordia University, Montreal, QC, Canada
\AND
\name Abdelhak Bentaleb \email \texttt{abdelhak.bentaleb@concordia.ca} \\
\addr Department of Computer Science and Software Engineering \\
Concordia University, Montreal, QC, Canada}

\begin{document}

\maketitle

\begin{abstract}
Tabular foundation models now scale past a billion parameters, with nearly all weights concentrated in deep stacks of non-shared in-context learning (ICL) blocks.
We ask whether these pretrained models can be compressed substantially after pretraining while preserving as much of their zero-shot accuracy and calibration as possible, \newblue{without training a smaller architecture from scratch}.
Weight-tied recurrence is a natural candidate, yet naively pruning or looping a pretrained stack collapses probability calibration even though \newblue{adjacent core layers exhibit gradual representational evolution under standard similarity metrics}.
\newblue{Auditing five pretrained backbones points to a scale-mismatch mechanism in pre-norm ICL stacks}: they develop a steep unnormalized norm ramp in their final layers that standard scale-invariant similarity metrics miss, so feeding a low-norm looped state directly into the readout block overwhelms its residual branch and distorts predictions.
Guided by this finding, we introduce \textbf{Rondo}, an adapter-free post-training folding framework that pairs a Prelude-Loop-Coda layout with a learned pre-coda norm bridge and \newblue{shared sinusoidal step gating}, distilled from a frozen teacher using synthetic-only student updates.
Across four pretrained backbones from $27\text{M}$ to $1.64\text{B}$ parameters on TabArena-v0.1 (38 datasets, 5 folds), $4\times$ unique-block compression transfers cleanly to decoupled predictors (TabICLv2, TabPFN-v3, and TabFM): Rondo retains $97.6\%$--$98.6\%$ of teacher binary ROC-AUC, stays within $0.03$--$0.08$ nats of teacher multiclass log-loss, cuts weight memory by over $70\%$, accelerates ICL inference by more than $2.5\times$, and beats default XGBoost on $28$--$30$ of $38$ datasets.
Finally, we map where recurrence helps most (tight capacity budgets, billion-scale models, and extended distillation) and where it hits an architectural limit (interleaved post-norm TabPFN-2.5, which improves over its $K=1$ control yet stays below default XGBoost).
\end{abstract}

\section{Introduction}
Prior-data fitted tabular foundation models such as TabPFN-v2~\citep{hollmann2025accurate}, TabICL~\citep{qu2025tabicl}, TabICLv2~\citep{qu2026tabiclv2}, and TabFM~\citep{kong2026tabfm,google2026tabfm} have reshaped zero-shot tabular classification by performing in-context learning (ICL) over entire datasets in a single forward pass.
As these models scale from tens of millions of parameters (TabICLv2, TabPFN-v3) to over a billion ($1.64\text{B}$ TabFM), nearly the entire weight and compute footprint concentrates in one component: a deep stack of non-shared ICL transformer blocks that holds over $93\%$ of TabICLv2's parameters and nearly $99\%$ of TabFM's.
At billion-parameter scale, even 16-bit weights require over $3$\,GiB of memory before accounting for long-context KV caches, making CPU or edge deployment difficult without structural compression alongside quantization.

Weight-tied recurrence offers a natural structural alternative, treating the ICL predictor as an iterative solver~\citep{dehghani2019universal,giannou2023looped,yang2024looped}.
Recent looped tabular models, including LoopICL~\citep{balef2026loopicl}, Tab-Loop~\citep{vaidhya2026tabloop}, and ElTab~\citep{komisarczyk2026eltab}, show that recurrent cores can match deep predictors when pretrained from scratch, much like recurrent-depth language models such as Huginn~\citep{geiping2025scaling} and Ouro~\citep{zhu2025ouro}.
In the language domain, Relaxed Recursive Transformers~\citep{bae2025relaxed} convert pretrained non-shared models into recursive ones post-training, but rely on layer-wise LoRA adapters to preserve autoregressive generation.
We ask whether an already-pretrained tabular foundation model can be folded post-training without inference-time LoRA adapters, and what mechanistic obstacle prevents naive weight tying from working.

Naive post-training folding fails immediately on tabular predictors: pruning middle blocks degrades accuracy, while looping retained blocks collapses probability calibration and pushes log-loss toward random guessing.
Auditing five pretrained backbones spanning decoupled pre-norm (TabICLv2, TabPFN-v3), interleaved post-norm (TabPFN-v2, TabPFN-2.5), and decoupled Sandwich-RMSNorm (TabFM) \newblue{points to a concrete mechanism}.
\newblue{Whereas prior layer-similarity analyses relied on scale-invariant Linear CKA~\citep{balef2026isonelayer} and observed slow representational evolution across adjacent layers}, inspecting the \emph{unnormalized} pre-norm residual stream uncovers a sharp two-phase structure: a norm-stationary iterative core followed by a multi-fold terminal norm ramp into the readout layers.
Naive looping breaks calibration because it feeds a low-norm core activation directly into a terminal block calibrated for a ramped residual stream, allowing the sublayer update to swamp the identity branch and rotate predictions off the readout manifold.
On TabICLv2, inserting a training-free \newblue{isotropic} norm bridge before the terminal block cuts log-loss by nearly $20\%$ relative without updating a single weight.

Guided by this norm-ramp diagnosis, we introduce \textbf{Rondo}\footnote{In music, a \emph{rondo} alternates a recurring principal theme before resolving into a distinct coda, mirroring our Prelude-Loop-Coda recurrence.}, an adapter-free post-training folding framework.
Rondo leaves upstream feature embedders frozen, adopts a Prelude-Loop-Coda partition to isolate the terminal readout interface, and pairs a learned channelwise pre-coda norm bridge with \newblue{shared sinusoidal step gating} ($<0.15\%$ parameter overhead) under stochastic loop depth training.
All student parameter updates come solely from distilling a frozen teacher on teacher-filtered, context-annealed synthetic priors (with zero real-data training), while architectural choices are gated on 12 OpenML development datasets prior to evaluation on TabArena-v0.1 and its strictly non-overlapping 33-dataset subset.

In summary, this paper makes three contributions:
\begin{enumerate}
    \item \textbf{Norm-Ramp Diagnosis of Post-Training Folding Failures:} Auditing five pretrained tabular backbones across pre-norm, post-norm, and Sandwich-RMSNorm regimes, we show that unnormalized residual scale (invisible to Linear CKA) governs post-folding calibration, and we demonstrate on TabICLv2 that restoring terminal scale with a training-free norm bridge cuts log-loss by nearly $20\%$ without weight updates.
    \item \textbf{Adapter-Free Post-Training Folding (Rondo):} Building on this diagnosis, we combine a learned pre-coda norm bridge, \newblue{shared sinusoidal step gating}, and synthetic-prior curriculum distillation from a frozen teacher to fold pretrained checkpoints up to $1.64\text{B}$ parameters on a single GPU without inference-time LoRA adapters.
    \item \textbf{Empirical Compression Boundaries on TabArena-v0.1:} Across all 38 classification tasks (and the strictly non-overlapping 33-task subset), we map where post-training recurrence pays off. Full quantized teachers remain the ceiling when memory allows, and mild pruning favors a single pass. At $4\times$ unique-block compression, however, folded decoupled models stay \revblue{within approximately $2.1$ points ($\ge 97.6\%$)} of teacher binary ROC-AUC with tight multiclass calibration, cut weight memory by over $70\%$, accelerate ICL inference by more than $2.5\times$, and outperform default XGBoost. Recurrence delivers its widest gains under tighter capacity starvation and extended distillation, whereas interleaved TabPFN-2.5 marks the architectural limit.
\end{enumerate}

\section{Related Work}

\paragraph{Tabular Foundation Models and Architectural Bottlenecks.}
Prior-data fitted networks such as TabPFN-v2~\citep{hollmann2025accurate}, TabICL~\citep{qu2025tabicl}, TabICLv2~\citep{qu2026tabiclv2}, and TabFM~\citep{kong2026tabfm,google2026tabfm} deliver strong zero-shot accuracy on TabArena~\citep{erickson2025tabarena} through synthetic-prior pretraining.
Architecturally, decoupled models (TabICLv2, TabPFN-v3, TabFM) separate column and row embedding from a deep dataset-level ICL predictor that holds nearly all parameters, whereas interleaved models (TabPFN-v2, TabPFN-2.5) entangle per-feature and per-sample attention inside every block.
Rather than re-architecting the embedders, Rondo folds only the pretrained ICL predictor and audits both decoupled and interleaved backbones to establish how architectural decoupling governs the post-folding accuracy ceiling and the relative recovery gained from recurrence.

\paragraph{Weight-Tied and Recursive Transformers.}
Cross-layer weight sharing has been studied extensively during pretraining, from Universal Transformers~\citep{dehghani2019universal} and ALBERT~\citep{lan2020albert} to analyses of looped transformers as iterative solvers~\citep{giannou2023looped,yang2024looped}.
Recurrent-depth language models such as Huginn~\citep{geiping2025scaling} and Ouro~\citep{zhu2025ouro} scale latent test-time reasoning from scratch via Prelude-Recurrent-Coda weight sharing and adaptive exit.
For pretrained language models, Relaxed Recursive Transformers~\citep{bae2025relaxed} convert non-shared LLMs into recursive models post-training via uptraining, distillation, and layer-wise LoRA adapters.
Rondo borrows the Prelude-Loop-Coda topology from this literature, but differs in both mechanism and problem setting: rather than pretraining from scratch or patching autoregressive LLMs with inference-time LoRA adapters, we diagnose a tabular calibration failure driven by unnormalized pre-norm scale accumulation and resolve it with a channelwise pre-coda norm bridge and \newblue{shared sinusoidal step gating} ($<0.15\%$ parameters).

\paragraph{Looped Tabular Foundation Models.}
Closest to our setting, \citet{balef2026isonelayer} documented \newblue{high layer-wise CKA and cosine similarity} across tabular foundation models and demonstrated looped pretraining from scratch on a small \texttt{nanoTabPFN} prototype, followed by LoopICL~\citep{balef2026loopicl}, which pretrained a single looped block from scratch to match deep tabular models.
Tab-Loop~\citep{vaidhya2026tabloop} pretrains a four-block tied TabICLv2-style predictor from scratch and matches its untied baseline at higher recurrent block count while using adaptive halting to trim average depth.
Concurrent work, ElTab~\citep{komisarczyk2026eltab}, trains a single looped tabular transformer from scratch with random early-exit supervision for elastic inference budgets.
Rondo complements these from-scratch methods along two axes: (i) it folds already-pretrained checkpoints post-training without repeating full pretraining; and (ii) whereas \citet{balef2026isonelayer} relied on scale-invariant CKA and cosine metrics, we show that auditing the unnormalized pre-norm residual stream is essential to uncover the terminal norm ramp that governs probability calibration.

\paragraph{Step-Conditioned Residual Gating and Synthetic Distillation.}
Depth-wise residual methods~\citep{kimi2026attnres,zhao2026loopres} attend over prior layer states during pretraining or supervised fine-tuning.
In contrast, Rondo modulates weight-tied post-training recurrence purely through \newblue{shared sinusoidal step gating} ($\alpha_k = W_\alpha \phi(k) + \alpha_0$) for adaptive test-time depth, distilling the frozen teacher~\citep{hinton2015distilling} solely on teacher-filtered synthetic priors.

\section{Mechanistic Study and Latent Analysis}
\label{sec:mechanistic}

\subsection{Two-Regime Decomposition and Cross-Architecture Audit}
Before designing a folding scheme, we ask why naive post-training looping breaks calibration \newblue{despite gradual latent evolution across the middle layers of the stack}.
We audit the pretrained 12-layer ICL predictor of TabICLv2 (indexing layers $l \in \{1, \dots, N\}$) across six OpenML classification datasets (\textit{credit-g}, \textit{diabetes}, \textit{tic-tac-toe}, \textit{kc2}, \textit{banknote-authentication}, and \textit{ilpd}) using residual update ratios $\|\Delta h_l\|_2 / \|h_l\|_2$, mean output L2 norms $\|h_{\text{out}}\|_2$, Linear CKA~\citep{kornblith2019similarity}, and adjacent cosine similarity.
Each TabICLv2 block is a pre-norm attention-and-MLP layer ($d=512$, 8 heads) in which all rows attend exclusively to the labeled context rows.

Crucially, we measure representations on the \emph{unnormalized pre-norm residual stream}, meaning the output of each block prior to \newblue{TabICLv2's} final output RMSNorm.
Inspecting activations after \newblue{a final normalization layer (whether RMSNorm or LayerNorm, up to affine gains)} rescales every layer to \newblue{fixed L2 norm $\sqrt{d}$ (unit RMS)}, hiding scale dynamics across depth.
In a pre-norm architecture ($h_{l+1} = h_l + f_l(\operatorname{Norm}(h_l))$), residual updates accumulate directly on the unnormalized stream, and in Rondo the loop's unnormalized output feeds directly into the readout coda.
Diagnosing scale compatibility therefore requires measuring pre-norm magnitudes directly.

\begin{figure}[t]
\centering
\includegraphics[width=0.90\linewidth]{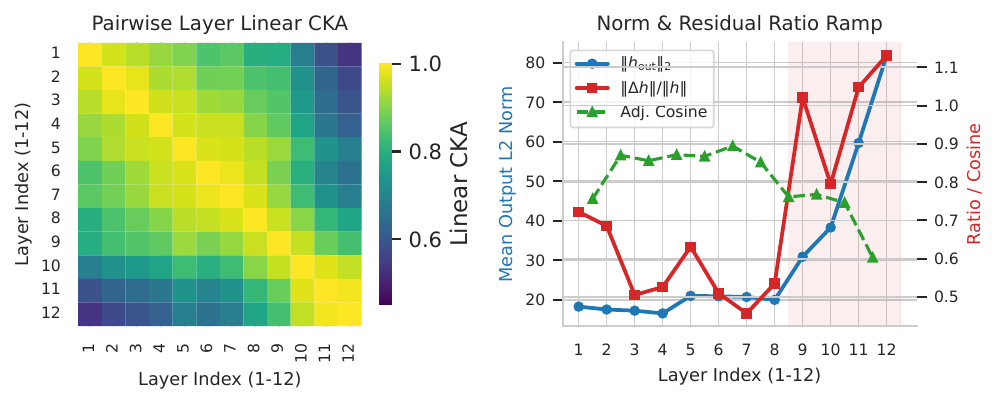}
\caption{Layer-wise diagnostics of TabICLv2's 12-layer ICL predictor: pairwise Linear CKA across layers $L_1$--$L_{12}$ (left) shows gradual banded-diagonal drift accelerating into $L_{10}$--$L_{12}$, while unnormalized output norms and residual update ratios (right) exhibit a sharp dynamical transition beginning at Layer~9 (shaded).}
\label{fig:two_regime}
\end{figure}

Figure~\ref{fig:two_regime} (with exact per-layer values in Appendix Table~\ref{tab:two_regime}) exposes a sharp two-regime transition that scale-invariant Linear CKA alone cannot see.
Across \textbf{Regime~1 (Layers~1--8)}, residual update ratios stay bounded, unnormalized output norms remain nearly flat at $16.53$--$20.98$, and adjacent cosine similarity stays high ($0.757$--$0.894$), while pairwise CKA shows only gradual banded-diagonal drift.
Beginning abruptly at Layer~9 (\textbf{Regime~2, Layers~9--12}), residual update ratios exceed unity and activation norms expand fourfold to $81.80$ at the final block.
Geometric divergence concentrates in the terminal layers, where adjacent cosine similarity drops to $0.603$ at Layer~11 while Linear CKA remains $0.991$, diagnosing scale amplification paired with late angular rotation rather than representational collapse.
Because Linear CKA is invariant to isotropic scaling and orthogonal rotations, a CKA-only audit is mathematically blind to the fourfold norm jump that breaks naive looping.

\begin{table}[t]
\centering
\caption{Cross-architecture audit of five pretrained models (layers indexed $1\dots N$). For TabFM, the norm columns report first and final layer values, and the adjacent-similarity core range excludes the first two transitions. Query-row metrics are averaged equally across the six datasets at each layer before computing ranges (stratified 70/30 split, at most 1,000 rows, seed 42).}
\label{tab:cross_arch}
\resizebox{\linewidth}{!}{%
\begin{tabular}{llrrrr}
\toprule
Model & Norm \& Topology & Core $\|h_{\mathrm{out}}\|$ & Final $\|h_{\mathrm{out}}\|$ & Core Adj.\ CKA / Cos & Late Coda Adj.\ CKA / Cos \\
\midrule
TabICLv2 (12L)   & Pre-Norm, Decoupled ICL         & 16.53--20.98  & 81.80   & 0.954--0.984 / 0.757--0.894 & 0.991 / 0.603 (L11) \\
TabPFN-v2 (12L)  & Post-Norm, Interleaved          & 13.86         & 13.86   & 0.905--0.989 / 0.481--0.843 & 0.889 / 0.287 (L8)  \\
TabPFN-2.5 (24L) & Post-Norm, Interleaved          & 13.86         & 13.86   & 0.886--1.000 / 0.908--0.983 & 0.637 / 0.692 (L22--L23) \\
TabPFN-v3 (24L)  & Pre-Norm, Decoupled ICL         & 6.18--8.84    & 21.41   & 0.981--0.999 / 0.931--0.967 & 0.967 / 0.832 (L22--L23) \\
TabFM (24L)      & Sandwich-RMSNorm, Decoupled ICL & 101.5 (first) & 1600.0  & 0.978--1.000 / 0.986--0.998 & 0.999 / 0.998 (L22--L23) \\
\bottomrule
\end{tabular}%
}
\end{table}

\begin{figure}[t]
\centering
\includegraphics[width=0.90\linewidth]{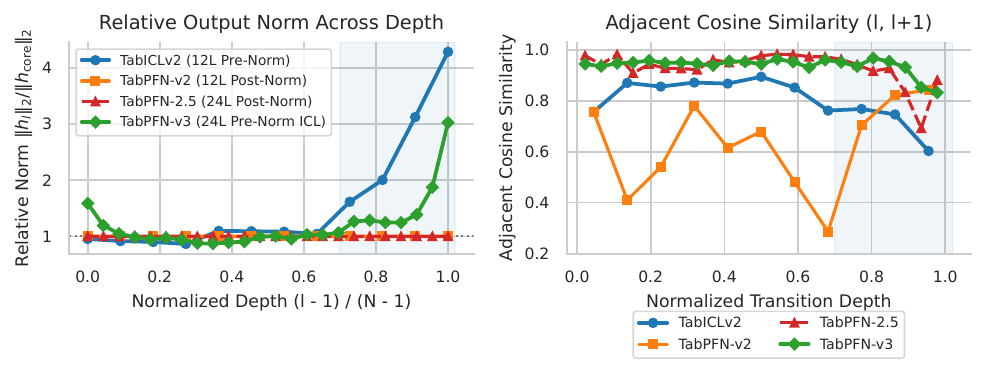}
\caption{Cross-architecture comparison of the four pre-norm and post-norm models across normalized depth $(l-1)/(N-1)$: relative output L2 norm normalized by each model's core median norm (left, dotted line at $1.0\times$) and adjacent cosine similarity (right) on the same six OpenML datasets. TabFM's Sandwich-RMSNorm trajectory ($101.5 \to 1600.0$) is summarized in Table~\ref{tab:cross_arch} and plotted separately in Figure~\ref{fig:tabfm_mechanistic}.}
\label{fig:cross_arch}
\end{figure}

To test whether these dynamics generalize across architectures, we repeat the identical six-dataset audit across three generations of TabPFN (TabPFN-v2, TabPFN-2.5, and TabPFN-v3) alongside $1.64\text{B}$ TabFM (Table~\ref{tab:cross_arch}).
Figure~\ref{fig:cross_arch} contrasts the four pre-norm and post-norm models on a shared relative-norm axis, while TabFM's larger Sandwich-RMSNorm growth is detailed in Section~\ref{sec:tabfm_scaling}.
These measurements separate the five backbones into three distinct normalization regimes.
First, \textbf{interleaved post-norm backbones} (TabPFN-v2 and TabPFN-2.5) apply non-affine post-norm inside every block ($\operatorname{Norm}(h_l + f_l(h_l))$), clamping output norms flat at $1.0\times$ across all layers in Figure~\ref{fig:cross_arch} (left).
While 24-layer TabPFN-2.5 maintains high adjacent cosine similarity through its middle layers before dipping sharply in Layers~22--24 (Figure~\ref{fig:cross_arch}, right), its full pairwise CKA matrix in Appendix Figure~\ref{fig:tabpfn_heatmaps} exhibits localized block structure across early layers compared to decoupled TabPFN-v3.
Second, \textbf{decoupled pre-norm predictors} (TabICLv2 and TabPFN-v3) reproduce the same two-phase signature: both remain flat near $1.0\times$ across their core layers before surging threefold to fourfold in the shaded terminal readout region alongside late angular rotation (Figure~\ref{fig:cross_arch}).
TabICLv2 reaches higher absolute norms than TabPFN-v3 because it concentrates computation into 12 larger-step blocks rather than 24 gentler ones.
Third, \textbf{decoupled Sandwich-RMSNorm}~\citep{zhang2019rmsnorm} in TabFM normalizes each sublayer update before addition ($h + \operatorname{RMSNorm}_{\text{out}}(f(\operatorname{RMSNorm}_{\text{in}}(h)))$), allowing the residual stream to grow smoothly from $101.5$ to $1600.0$ across depth while successive states remain closely aligned (Table~\ref{tab:cross_arch}).

These three regimes predict how each architecture responds to folding.
Decoupled pre-norm and Sandwich-RMSNorm predictors keep column and row embedders intact and require preserving residual scale into the coda, whereas folding interleaved TabPFN-2.5 removes entangled feature-and-row stages that are harder to recover by looping.
Because width, pretraining data, and normalization co-vary across released checkpoints, this audit characterizes the released families jointly rather than isolating each factor via controlled pretraining.

\subsection{Norm Mismatch and Latent Trajectory Alignment}
Guided by this decomposition, we tested training-free 5-block topologies on 12 OpenML development datasets using a $(1,3,1)$ split: one input prelude, a three-block recurrent middle core, and the terminal readout block.
Looping this topology improves accuracy over non-looped pruning, yet severely degrades probability calibration (driving log-loss up to $0.64$ with extreme underconfidence, corresponding to oracle temperature $T < 1$ that flattens predicted probabilities toward uniform).
The mechanism follows directly from the pre-norm update rule ($h_{12} = h_{11} + f_{12}(\operatorname{Norm}(h_{11}))$): the sublayer $f_{12}$ receives a unit-normalized input and emits an update calibrated to the ramped Regime~2 residual stream.
When naive looping feeds $L_{12}$ a low-norm Regime~1 activation instead, the sublayer update swamps the identity branch and rotates the representation off the readout manifold; because the final output normalization only rescales global magnitude \emph{after} this distorted sum, it cannot undo the directional error.
Restoring the pre-coda scale on TabICLv2 via a training-free \newblue{per-row isotropic norm bridge,}
\begin{equation}
\newblue{z_K \leftarrow z_K \cdot \frac{\tau_{\mathrm{norm}}}{\max(\|z_K\|_2, 10^{-6})}, \qquad \tau_{\mathrm{norm}} = 55.0,}
\end{equation}
\newblue{where $\tau_{\text{norm}}$ matches the teacher's pre-$L_{12}$ norm,} immediately rebalances the residual-to-update ratio inside $L_{12}$, cutting log-loss by nearly $20\%$ relative and lifting ROC-AUC with zero parameter updates \revblue{(Table~\ref{tab:tf_norm_bridge})}.

\begin{table}[t]
\centering
\caption{\revblue{Training-free $(1,3,1)$ folding diagnostics on TabICLv2 across the 12 OpenML development datasets ($n_{\mathrm{est}}=1$, $70/30$ split, max $2{,}000$ rows, seeds $\{42, 123\}$). Naive looping drives severe underconfidence (oracle temperature $T \approx 0.15\text{--}0.20 < 1$), while a training-free \newblue{isotropic} norm bridge ($\|z_K\|_2 \to 55$) cuts log-loss by $19.2\%$ relative with zero weight updates.}}
\label{tab:tf_norm_bridge}
\resizebox{\linewidth}{!}{%
\begin{tabular}{lrrrrrrr}
\toprule
Training-Free Configuration & $K$ & Damping $\alpha$ & Bridge Target & Acc.\ $\uparrow$ & ROC-AUC $\uparrow$ & Log-Loss $\downarrow$ & Oracle $T$ \\
\midrule
Original 12L Teacher               & 1 & --   & --    & 0.8712 & 0.9115 & 0.2706 & 1.04 \\
Pruned $(1,3,1)$                   & 1 & --   & --    & 0.7927 & 0.8645 & 0.6384 & 0.19 \\
Plain Loop $(1,3,1)$               & 2 & 1.00 & --    & 0.7962 & 0.8601 & 0.6199 & 0.20 \\
Damped Loop $(1,3,1)$              & 2 & 0.50 & --    & 0.8164 & 0.8643 & 0.6413 & 0.15 \\
Damped Loop + \newblue{Isotropic} Norm Bridge   & 2 & 0.50 & 55.0  & \textbf{0.8253} & \textbf{0.8733} & \textbf{0.5180} & 0.30 \\
\bottomrule
\end{tabular}%
}
\end{table}

\begin{figure}[t]
\centering
\includegraphics[width=0.90\linewidth]{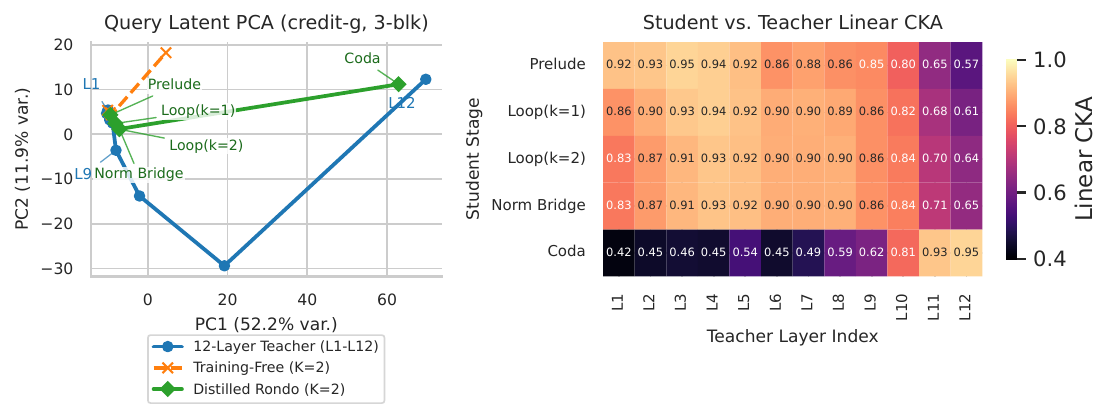}
\caption{Query-row latent PCA trajectories for $4\times$ unique-block compressed 3-block TabICLv2 Rondo (\newblue{$8\mathrm{K}$ steps}, $K=2$) on OpenML \textit{credit-g} (top two components capture 64.1\% of teacher variance, left) and Linear CKA alignment between the distilled student stages and the teacher's 12 layers (right); the 5-block ($2.4\times$) \newblue{$8\mathrm{K}$-step} counterpart appears in Appendix Figure~\ref{fig:latent_pca_5block}.}
\label{fig:latent_pca}
\end{figure}

Figure~\ref{fig:latent_pca} illustrates how distillation aligns the folded student with both teacher regimes on OpenML \textit{credit-g}.
In the PCA projection (left), the distilled student follows a shorter trajectory that terminates near the teacher's final state.
The full Linear CKA matrix (right) confirms a clean division of labor: the prelude, recurrent loop iterations, and norm bridge stay closely aligned with the teacher's stationary core, while the dedicated coda executes the sharp Regime~2 transition to match the final readout layers.
The 5-block counterpart exhibits the same two-stage alignment (Appendix Figure~\ref{fig:latent_pca_5block}).

\subsection{Synthetic Prior Entropy and Context-Length Generalization}
Distilling a folded student solely on synthetic data introduces two failure modes that must be controlled to preserve generalization.
First, although distilling on a simple synthetic MLP prior optimizes smoothly, introducing TabICLv2's full mixed-SCM prior at batch size~1 degrades downstream accuracy.
Auditing sampled mixed-SCM tasks rules out numerical or padding artifacts and isolates the cause: raw mixed-prior tasks frequently carry high predictive entropy and low teacher accuracy, producing flat, noisy soft targets that destabilize a recurrent student coordinating multi-step updates.
Second, because TabICLv2 uses length-aware query attention scaling, distilling exclusively on short synthetic tables leaves the folded loop blocks and step gates uncalibrated for the sharper attention distributions encountered on larger TabArena datasets.
Both findings motivate our teacher-quality filtering, multi-task student batching, and two-stage context curriculum in Section~\ref{sec:method}.

\section{Methodology: Rondo}
\label{sec:method}

\subsection{Prelude-Loop-Coda Topology and Step Gating}
Rondo leaves upstream column and row embedders frozen and partitions a pretrained $N$-layer ICL stack into three stages: an input \textbf{Prelude} $\mathcal{P}$, a weight-tied recurrent \textbf{Loop Core} $\mathcal{L}$ executed for $K$ iterations, and a terminal \textbf{Coda} $\mathcal{C}$.
Throughout this paper, compression factors such as $2.4\times$, $4\times$, and $4.8\times$ denote \textbf{unique-block parameter compression} of the ICL stack ($N$ teacher blocks divided by unique retained blocks), distinct from executed layer count or FLOPs.
On 12-layer TabICLv2, we evaluate a mild $2.4\times$ 5-block $(1,3,1)$ layout ($\mathcal{P}=[L_1]$, $\mathcal{L}=[L_4, L_6, L_7]$, $\mathcal{C}=[L_{12}]$) and a tighter $4\times$ 3-block $(1,1,1)$ layout ($\mathcal{P}=[L_1]$, $\mathcal{L}=[L_6]$, $\mathcal{C}=[L_{12}]$, reducing total model parameters by $70\%$ and executing only 4 ICL layers at $K=2$).
On 24-layer backbones (TabPFN-v3, TabPFN-2.5, and TabFM), the same principle yields a $4\times$ 6-block $(1,3,2)$ stack with a two-block coda to cover the wider terminal transition, alongside a $4.8\times$ 5-block $(1,2,2)$ stack on TabPFN-v3 to probe tighter capacity starvation.

\begin{figure}[t]
\centering
\includegraphics[width=0.92\linewidth]{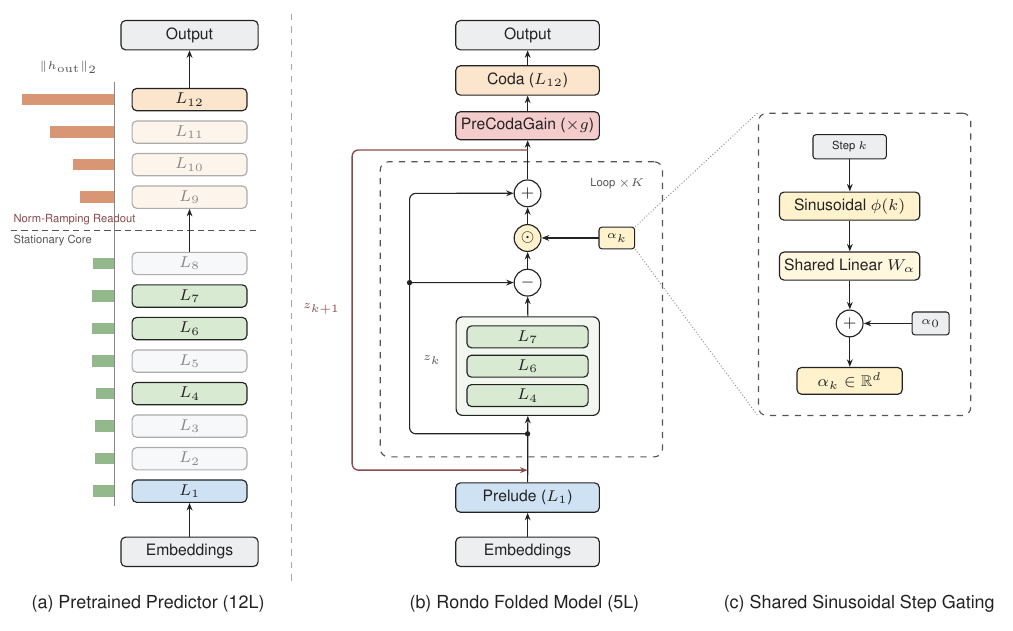}
\caption{Overview of Rondo's Prelude-Loop-Coda architecture. (a) Pretrained 12-layer TabICLv2 ICL predictor showing the stationary core ($L_1$--$L_8$) and norm-ramping readout ($L_9$--$L_{12}$). (b) Rondo folded architecture with gated residual updates ($\alpha_k$) and pre-coda norm bridge ($\times g$). (c) \newblue{Shared sinusoidal step gating} computing $\alpha_k = W_\alpha \phi(k) + \alpha_0$ to modulate each recurrent pass.}
\label{fig:architecture_tikz}
\end{figure}

Each stage maps directly onto the mechanistic audit in Section~\ref{sec:mechanistic}.
The prelude ingests raw row and label embeddings $R + E(y_{\text{train}})$ and projects them into the core subspace, so it remains dedicated rather than tied into the loop.
The loop core is drawn from the interior of the stationary core, where output norms sit flat, residual updates bottom out, and adjacent similarity peaks.
The coda retains the terminal readout layers interfacing with the final output \newblue{normalization} and classification head, paired with a learned channelwise pre-coda scaling vector $g \in \mathbb{R}^{d}$ to bridge the Regime~1 to Regime~2 scale jump (Figure~\ref{fig:architecture_tikz}).

Even after distillation, plain weight-tied recurrence fails to match a non-looped $K=1$ control (Table~\ref{tab:cross_ablation}): repeatedly applying identical weights with unmodulated updates causes the hidden state to drift or stall in the middle-block subspace.
Let $z_0 = \mathcal{P}(R + E(y_{\text{train}}))$ denote the prelude output and $k \in \{0, \dots, K-1\}$ the loop step.
Rondo modulates each recurrent pass through a learned channelwise gate $\alpha_k \in \mathbb{R}^{d}$:
\begin{equation}
    z_{k+1} = z_k + \alpha_k \odot \big(\mathcal{L}(z_k) - z_k\big),
\end{equation}
before applying the channelwise pre-coda scaling vector $g \in \mathbb{R}^{d}$ to bridge $z_K$ into $\mathcal{C}$ and the classification head.
For fixed $K=3$, unconstrained per-step gating plus pre-coda scaling adds only $2{,}048$ parameters ($0.016\%$ of the compressed 5-block TabICLv2 model).

\subsection{Continuous-Step Recurrence and Curriculum Distillation}
To support variable test-time compute without retraining and prevent overfitting to synthetic tasks, our adaptive-$K$ variant replaces unconstrained per-step gates with \newblue{shared sinusoidal step gating}, parameterizing $\alpha_k$ via a shared linear projection of a sinusoidal step embedding $\phi(k) \in \mathbb{R}^{32}$:
\begin{equation}
    \alpha_k = W_\alpha \phi(k) + \alpha_0.
\end{equation}
This adds roughly $16.9\text{K}$ parameters ($0.13\%$ of the compressed 5-block TabICLv2 model).
\revblue{Whereas unconstrained per-step gates degrade downstream TabArena generalization relative to plain looping (Table~\ref{tab:cross_ablation}),} sharing $W_\alpha$ across steps under stochastic loop depth sampling ($K \sim \operatorname{Uniform}\{1, 2, 3, 4\}$) regularizes step adaptation and unlocks variable test-time compute.
At inference, $K$ can be chosen anywhere within the trained horizon ($K \in \{1\text{--}4\}$) or exited early at the smallest $K$ whose mean normalized query entropy $H(p_K)/\log C$ falls below a threshold $\tau_{\text{ent}}$.

All unique predictor blocks (3, 5, or 6), \newblue{shared sinusoidal step gating}, and pre-coda scaling are jointly distilled from the frozen teacher on synthetic tasks only via four design choices addressing the failure modes in Section~\ref{sec:mechanistic}:
\begin{itemize}
    \item \textbf{Teacher Quality Filtering:} Tasks are sampled equally from a clean MLP-SCM generator and the broader mixed-SCM prior (trees, graphs, MLPs). Mixed-SCM tasks where the frozen teacher achieves query accuracy below $0.75$ or normalized predictive entropy $H(p)/\ln C > 0.75$ are rejected before updating the student, ensuring uniform filtering across binary and multiclass tasks ($C \le 10$).
    \item \textbf{Multi-Task Student Batching:} Keeping the teacher strictly frozen, student updates are averaged over $64$ accepted tasks per optimizer step ($4$ tasks per step for $1.64\text{B}$ TabFM; cosine decay, with exact per-backbone learning rates and micro-batching in Appendix Table~\ref{tab:repro_configs}).
    \item \textbf{Two-Stage Context Curriculum:} Stage~A ($75\%$ of updates) samples table lengths $n \in [128, 1024]$; Stage~B (final $25\%$) mixes $n \in [256, 1024]$ and $n \in [1024, 3072]$ equally to calibrate length-dependent attention scaling.
    \item \textbf{Objective:} Active-class-masked KL divergence distillation~\citep{hinton2015distilling} ($\tau=2.0$) combined with pre-readout hidden-state MSE ($\lambda_{\text{hid}}=0.1$).
\end{itemize}

\section{Experiments}
\label{sec:experiments}

\subsection{Experimental Setup}
We evaluate curriculum-distilled folded models against parameter-matched non-looped controls ($K=1$), fixed-depth Rondo, full-depth quantized teachers, and classical tree baselines (Random Forest, \citealt{breiman2001random}; XGBoost, \citealt{chen2016xgboost}).
Crucially, our non-looped Control ($K=1$) is a strong structural Rondo ablation rather than naive pruning: it inherits the identical Prelude-Coda partition, learned \texttt{PreCodaGain} norm bridge, and teacher-filtered synthetic curriculum, differing only by fixing $K=1$ without looping so that comparisons isolate the effect of weight-tied recurrence alone.
Unless noted otherwise, every distilled backbone follows one unified protocol: $8{,}000$ student optimizer updates on a dedicated per-teacher $16{,}000$-task synthetic pool, with the teacher frozen and zero real-data training updates.
Architectural and curriculum choices are gated on 12 OpenML development datasets (2 seeds each) prior to evaluation on all 38 supervised classification datasets of TabArena-v0.1~\citep{erickson2025tabarena}.
Because 5 of those 12 development datasets (\textit{credit-g}, \textit{diabetes}, \textit{bank-marketing}, \textit{blood-transfusion-service-center}, and \textit{qsar-biodeg}) also appear in TabArena-v0.1, we verify every ranking on the strictly non-overlapping 33-task subset in Appendix Table~\ref{tab:tabarena_elo}.
TabArena evaluations use $n_{\text{est}}=8$ ensemble views under uncapped 5-fold stratified cross-validation (190 dataset-folds, seed~42).
To measure practical predictive and calibration quality directly, the main text leads with TabArena's native task metrics: mean \textbf{binary ROC-AUC} ($\uparrow$) and percentage of full teacher retained, mean \textbf{multiclass log-loss} ($\downarrow$), mean \textbf{accuracy} ($\uparrow$), and head-to-head \textbf{dataset wins against default XGBoost} ($W/38$).
Because TabArena mixes binary and multiclass tasks, we provide complete \textbf{Bradley-Terry Elo}~\citep{bradley1952rank} tournaments (anchored at $\mathrm{XGBoost (default)} = 1500.0$ with $95\%$ bootstrap CIs) in \revblue{Appendices~\ref{app:tabpfn_analysis} and~\ref{app:extended_results}}: a single \textbf{global tournament} at the matched \newblue{$8\text{K}$-step} budget (Appendix Table~\ref{tab:tabarena_elo}) and separate \textbf{per-backbone tournaments} for distillation \newblue{step-budget} scaling (\newblue{$2\text{K}$--$16\text{K}$ steps}, Appendix Table~\ref{tab:distill_scaling}) and Fold~0 ablations.
Throughout, Elo values are comparable only within their stated tournament scope.

\subsection{Development Benchmark and Test-Time Loop Scaling}
On the 12-dataset OpenML development suite, both 5-block ($2.4\times$) and 3-block ($4\times$) distilled Rondo models improve over their parameter-matched $K=1$ controls across accuracy, ROC-AUC, and log-loss (Table~\ref{tab:dev_gate}).
Sweeping test-time loop depth on TabArena-v0.1 Fold~0 at the matched \newblue{$8\text{K}$-step} budget (Table~\ref{tab:tts}), however, reveals how compression ratio governs iterative refinement on the broader benchmark: the tighter $4\times$-pruned 3-block model climbs monotonically across the trained horizon up to $K=4$, whereas the more abundant 5-block model peaks at $K=1$ (consistent with its over-distillation past $4\text{K}$ steps in Appendix Table~\ref{tab:distill_scaling}).
Even without distillation, iterating the pretrained middle block $[L_6]$ lifts 3-block Elo monotonically across $K=1\text{--}4$, demonstrating that the Regime~1 block already encodes a reusable refinement operator.
Extrapolating past the trained horizon ($K \ge 5$, Appendix Table~\ref{tab:test_time_scaling}) degrades Elo across every backbone, which is expected for a fixed-depth feedforward teacher rather than a contractive fixed-point solver.
Within the trained horizon, entropy-gated early exit smoothly trades average loop depth against multiclass calibration without retraining (Appendix Table~\ref{tab:early_exit}).

\begin{table}[t]
\centering
\footnotesize
\setlength{\tabcolsep}{4pt}
\begin{minipage}[t]{0.55\linewidth}
\centering
\caption{12-dataset OpenML dev \revblue{(GPU FP32, $n_{\mathrm{est}}=8$, $70/30$ split, max $5{,}000$ rows, seeds $\{42, 123\}$)}.}
\label{tab:dev_gate}
\begin{tabular}{lrrrr}
\toprule
Model & Exec.\ & Acc. & AUC & LL \\
\midrule
TabICLv2 (12L teacher)      & 12 & 0.8770 & 0.9164 & 0.2580 \\
5-Block Control ($K=1$)     &  5 & 0.8593 & 0.9061 & 0.3128 \\
5-Block Rondo ($K=2$)       &  8 & 0.8651 & 0.9076 & 0.2970 \\
5-Block Rondo ($K=3$)       & 11 & \textbf{0.8667} & \textbf{0.9077} & \textbf{0.2934} \\
\midrule
3-Block Control ($K=1$)     &  3 & 0.8537 & 0.9034 & 0.3288 \\
3-Block Rondo ($K=2$)       &  4 & \textbf{0.8574} & \textbf{0.9049} & \textbf{0.3169} \\
\bottomrule
\end{tabular}
\end{minipage}\hfill
\begin{minipage}[t]{0.43\linewidth}
\centering
\caption{Fold~0 test-time loop sweep.}
\label{tab:tts}
\begin{tabular}{rrrr}
\toprule
$K$ & 5-blk & 3-blk & 3-blk TF \\
\midrule
1 & 1653.0 & 1571.8 & 1055.4 \\
2 & 1644.3 & 1673.3 & 1140.4 \\
3 & 1634.7 & 1673.3 & 1247.3 \\
4 & 1592.2 & 1690.3 & 1290.8 \\
6 & 1491.1 & 1590.6 & -- \\
\bottomrule
\end{tabular}
\end{minipage}
\end{table}

\subsection{Evaluation on TabArena-v0.1}
\begin{figure}[t]
\centering
\includegraphics[width=\linewidth]{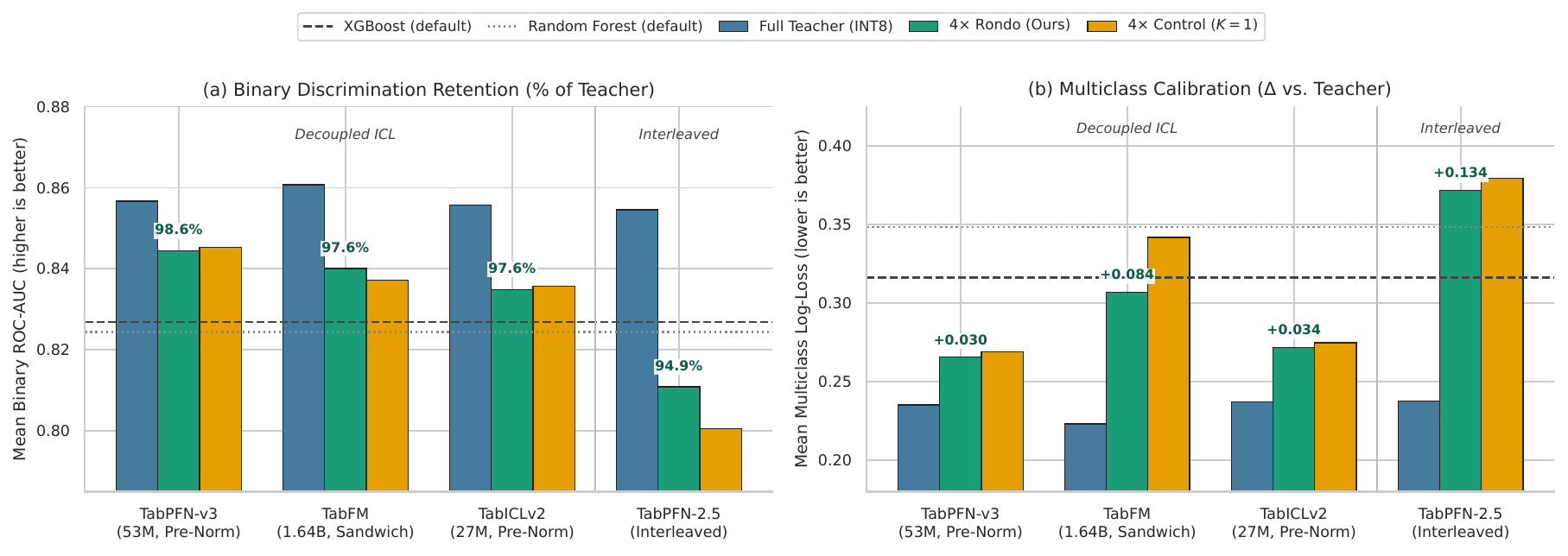}
\caption{Raw predictive and calibration fidelity on 5-fold TabArena-v0.1 (190 folds, matching Table~\ref{tab:tabarena}) under $4\times$ unique-block folding at $8\mathrm{K}$ steps. \textbf{(a)} Mean binary ROC-AUC with percentage of full INT8 teacher retained above each Rondo bar. \textbf{(b)} Mean multiclass log-loss (lower is better) with $\Delta$ relative to the teacher. Decoupled models retain $97.6\%$--$98.6\%$ of teacher AUC and outperform default XGBoost on both metrics, whereas interleaved TabPFN-2.5 degrades sharply.}
\label{fig:metric_retention}
\end{figure}

Figure~\ref{fig:metric_retention} and Table~\ref{tab:tabarena} evaluate all $8\text{K}$-step folded models alongside full-depth quantized teachers and classical tree baselines across TabArena-v0.1.
Leading with raw discrimination and calibration metrics makes the real cost of $4\times$ folding immediately clear.
On decoupled architectures (TabPFN-v3, TabICLv2, and $1.64\text{B}$ TabFM), post-training folding preserves nearly all of the teacher's predictive power, retaining over $97.5\%$ of teacher binary ROC-AUC while keeping multiclass log-loss close to the full teacher and well ahead of both default XGBoost and Random Forest.
Because Bradley-Terry Elo measures pairwise win frequency rather than metric distance, even a small, consistent teacher edge across 38 datasets stretches into a wide Elo gap.
Full-depth quantized teachers therefore remain the accuracy ceiling when memory allows, while Rondo offers a practical structural complement under strict memory and latency budgets.

Within this trade-off, our results cleanly separate the contribution of the folding interface from that of weight-tied recurrence.
Under mild $2.4\times$ pruning (5-block TabICLv2), single-pass capacity remains abundant, so the $K=1$ control outperforms 5-block Rondo, which over-distills past $4\text{K}$ steps (Appendix Table~\ref{tab:distill_scaling}).
At $4\times$ unique-block compression on $\le 53\text{M}$ pre-norm backbones (TabICLv2 and TabPFN-v3), the Prelude-Coda partition, learned pre-coda norm bridge, and teacher-filtered synthetic curriculum already recover $97.7\%$--$98.7\%$ of teacher binary ROC-AUC in a single pass ($K=1$), while looping improves multiclass calibration ($0.265$ vs.\ $0.269$ log-loss on TabPFN-v3; $0.272$ vs.\ $0.275$ on TabICLv2), raises point-estimate global Elo (Appendix Table~\ref{tab:tabarena_elo}, with overlapping $95\%$ CIs), and unlocks elastic test-time compute.
Notably, $4\times$ 3-block TabICLv2 Rondo beats the larger $2.4\times$ 5-block control on AUC, calibration, memory, and latency (Table~\ref{tab:quantization}).
Recurrence opens its widest margins at billion scale ($1.64\text{B}$ TabFM: $-0.035$ nats multiclass log-loss and $+5$ dataset wins vs.\ XGBoost at \newblue{$8\text{K}$ steps}, rising to $27/38$ head-to-head wins over Control at \newblue{$16\text{K}$ steps}\revblue{, with $26/12$ paired wins at \newblue{$8\text{K}$ steps}, $+134.3$ paired Elo, Wilcoxon $p=0.0057$, and binary ECE-15 cut from $0.043$ to $0.032$}), under tighter capacity starvation ($4.8\times$ TabPFN-v3, where single-pass $K=1$ Control starves at $0.823$ AUC and $18/38$ XGBoost wins while Rondo loops the two core blocks to recover $0.845$ AUC, $30/38$ wins, and \revblue{$37/1$ paired wins, $+627.2$ paired Elo, $p<0.0001$, even though $4\times$ 6-block Rondo remains the stronger absolute operating point}; Appendix Tables~\ref{tab:paired_stats} and~\ref{tab:distill_scaling}), and on interleaved TabPFN-2.5 ($+7$ wins vs.\ XGBoost, $10 \to 17/38$\revblue{; $26/12$ paired wins, $p=0.0024$}).

Finally, interleaved post-norm TabPFN-2.5 defines the architectural boundary.
Although recurrence improves binary AUC, multiclass log-loss, and dataset wins over its $K=1$ control, folding removes entangled feature-and-sample layers that looping cannot fully replace, leaving TabPFN-2.5 below default XGBoost on both metrics and confirming that decoupled ICL stacks are the right target for post-training folding.
Refitting the global Bradley-Terry Elo tournament on the strictly non-overlapping 33-dataset subset (Appendix Table~\ref{tab:tabarena_elo}) preserves every ranking and margin.

\begin{table}[t]
\centering
\caption{5-fold TabArena-v0.1 evaluation across all 38 classification tasks (190 folds) at the matched $8\mathrm{K}$-step synthetic distillation budget. Full quantized teachers and tree baselines require no distillation. \textbf{\% Teacher} denotes binary ROC-AUC retained relative to each backbone's full INT8 teacher; \textbf{Win vs.\ XGB} reports datasets where each model outperforms default XGBoost on TabArena's official task metric. Complete global Bradley-Terry Elo ratings (with 95\% CIs and 33-dataset non-overlap checks) appear in Appendix Table~\ref{tab:tabarena_elo}.}
\label{tab:tabarena}
\resizebox{\linewidth}{!}{%
\begin{tabular}{lrrrrr}
\toprule
Model & Bin.\ AUC $\uparrow$ & \% Teacher & Multi.\ LL $\downarrow$ & Acc.\ $\uparrow$ & Win vs.\ XGB \\
\midrule
TabFM (24L Teacher, INT8)                      & 0.861 & 100.0\% & 0.223 & 0.889 & 38 / 38 (100.0\%) \\
TabPFN-v3 (24L Teacher, INT8)                  & 0.857 & 100.0\% & 0.235 & 0.887 & 38 / 38 (100.0\%) \\
TabICLv2 (12L Teacher, INT8)                   & 0.856 & 100.0\% & 0.237 & 0.886 & 37 / 38 (97.4\%) \\
TabPFN-2.5 (24L Teacher, INT8)                 & 0.855 & 100.0\% & 0.238 & 0.886 & 38 / 38 (100.0\%) \\
\midrule
TabPFN-v3 Rondo ($K=2$, $4\times$)             & 0.844 &  98.6\% & \textbf{0.265} & \textbf{0.878} & \textbf{30 / 38} (78.9\%) \\
TabPFN-v3 Rondo ($K=3$, $4\times$)             & 0.843 &  98.5\% & \textbf{0.265} & \textbf{0.878} & 29 / 38 (76.3\%) \\
TabPFN-v3 Control ($K=1$, $4\times$)           & \textbf{0.845} & 98.7\% & 0.269 & 0.877 & \textbf{30 / 38} (78.9\%) \\
TabPFN-v3 Rondo ($K=3$, $4.8\times$)           & \textbf{0.845} &  98.6\% & 0.274 & 0.877 & \textbf{30 / 38} (78.9\%) \\
\revblue{TabPFN-v3 Control ($K=1$, $4.8\times$)} & \revblue{0.823} & \revblue{96.1\%} & \revblue{0.322} & \revblue{0.865} & \revblue{18 / 38 (47.4\%)} \\
\midrule
3-Block TabICLv2 Rondo ($K=2$, $4\times$)      & 0.835 &  97.6\% & \textbf{0.272} & 0.871 & \textbf{28 / 38} (73.7\%) \\
3-Block TabICLv2 Control ($K=1$, $4\times$)    & \textbf{0.836} & 97.7\% & 0.275 & \textbf{0.872} & \textbf{28 / 38} (73.7\%) \\
5-Block TabICLv2 Control ($K=1$, $2.4\times$)  & 0.831 &  97.1\% & 0.275 & 0.868 & 26 / 38 (68.4\%) \\
5-Block TabICLv2 Rondo ($K=2$, $2.4\times$)    & 0.825 &  96.4\% & 0.291 & 0.859 & 24 / 38 (63.2\%) \\
\midrule
TabFM Rondo ($K=3$, $4\times$, 411M ICL)       & \textbf{0.840} & 97.6\% & \textbf{0.307} & \textbf{0.874} & \textbf{28 / 38} (73.7\%) \\
TabFM Rondo ($K=2$, $4\times$, 411M ICL)       & \textbf{0.840} &  97.6\% & 0.309 & \textbf{0.874} & \textbf{28 / 38} (73.7\%) \\
TabFM Control ($K=1$, $4\times$, 411M ICL)     & 0.837 &  97.3\% & 0.342 & 0.870 & 23 / 38 (60.5\%) \\
\midrule
XGBoost (default)                              & 0.827 & --      & 0.316 & 0.872 & \revblue{Ref.\ (anchor)} \\
Random Forest (default)                        & 0.824 & --      & 0.349 & 0.874 & 14 / 38 (36.8\%) \\
\midrule
TabPFN-2.5 Rondo ($K=3$, $4\times$)            & \textbf{0.811} & 94.9\% & \textbf{0.372} & \textbf{0.854} & \textbf{17 / 38} (44.7\%) \\
TabPFN-2.5 Rondo ($K=2$, $4\times$)            & 0.810 &  94.8\% & 0.376 & 0.853 & 15 / 38 (39.5\%) \\
TabPFN-2.5 Control ($K=1$, $4\times$)          & 0.801 &  93.7\% & 0.380 & 0.850 & 10 / 38 (26.3\%) \\
\bottomrule
\end{tabular}%
}
\end{table}

\subsection{Deployment Efficiency, Quantization, and KV-Cache Footprint}
Parameter reduction only matters in deployment if it translates into lower resident memory and faster inference without degrading calibration.
Table~\ref{tab:quantization} benchmarks FP32 and Dynamic INT8 weight footprints alongside mean CPU ICL-predictor latency on the 12 OpenML development datasets, and summarizes multi-scale footprints and $4{,}096$-row ICL speedups across TabICLv2, TabPFN-v3, and $1.64\text{B}$ TabFM.
Dynamic INT8 quantization composes cleanly with weight-tied folding: quantized Rondo preserves FP32 accuracy and log-loss while outperforming quantized $K=1$ controls.
In particular, $4\times$ unique-block compressed 3-block TabICLv2 Rondo ($K=2$, executing 4 ICL layers) cuts resident INT8 weight memory to \textbf{$14.56$\,MiB} ($-71.3\%$ vs.\ the INT8 teacher) and achieves a \textbf{$2.75\times$ INT8 CPU ICL speedup}.

\begin{table}[t]
\centering
\caption{Unified FP32 vs.\ Dynamic INT8 resident weight RAM/VRAM (MiB) and mean CPU ICL-predictor latency (12 OpenML dev datasets, \revblue{CPU, $n_{\mathrm{est}}=8$, $70/30$ split, max $5{,}000$ rows, seeds $\{42, 123\}$,} 4 CPU threads). \revblue{The $0.0003$ accuracy difference versus Table~\ref{tab:dev_gate} ($0.8577$ vs.\ $0.8574$ for 3-block Rondo $K=2$) reflects GPU vs.\ CPU FP32 arithmetic; higher accuracy in Appendix Table~\ref{tab:shared_kv} ($0.8821$) reflects its $80/20$ split and seeds $\{0, 1\}$.} The second panel compares whole-model footprints and ICL speedups across architectures.}
\label{tab:quantization}
\resizebox{\linewidth}{!}{%
\begin{tabular}{llrrrrr}
\toprule
Model & Precision & Weight RAM/VRAM (MiB) & ICL (ms) & Accuracy & ROC-AUC & Log-Loss \\
\midrule
TabICLv2 (12-block)      & FP32 & 105.10 & 141.80 & 0.8764 & 0.9159 & 0.2600 \\
TabICLv2 (12-block)      & INT8 &  50.70 & 117.08 & 0.8763 & 0.9162 & 0.2597 \\
\midrule
5-Block Control ($K=1$)  & FP32 &  47.84 &  60.23 & 0.8648 & 0.9088 & 0.2966 \\
5-Block Control ($K=1$)  & INT8 &  22.59 &  51.86 & 0.8645 & 0.9087 & 0.2968 \\
5-Block Rondo ($K=2$)    & FP32 &  47.97 & 101.72 & 0.8669 & 0.9093 & 0.2853 \\
5-Block Rondo ($K=2$)    & INT8 &  22.59 &  84.99 & 0.8684 & 0.9095 & 0.2843 \\
5-Block Rondo ($K=3$)    & FP32 &  47.97 & 147.00 & 0.8676 & 0.9086 & 0.2848 \\
5-Block Rondo ($K=3$)    & INT8 &  22.59 & 116.41 & 0.8696 & 0.9090 & 0.2837 \\
\midrule
3-Block Control ($K=1$)  & FP32 &  31.48 &  37.68 & 0.8532 & 0.9038 & 0.3217 \\
3-Block Control ($K=1$)  & INT8 &  14.56 &  32.43 & 0.8513 & 0.9035 & 0.3220 \\
3-Block Rondo ($K=2$)    & FP32 &  31.61 &  49.31 & 0.8577 & 0.9053 & 0.3116 \\
3-Block Rondo ($K=2$)    & INT8 &  14.56 &  42.55 & 0.8581 & 0.9053 & 0.3121 \\
\bottomrule
\end{tabular}%
}

\vspace{0.5em}
\textbf{Multi-scale deployment at 4,096 rows per side} ($K=2$; ICL speedup versus the full teacher):\\[2pt]
\resizebox{\linewidth}{!}{%
\begin{tabular}{lrrrr}
\toprule
Backbone & Weight precision & Teacher $\to$ Rondo (MiB) & A100 ICL speedup & EPYC ICL speedup \\
\midrule
TabICLv2 (27M) & INT8 & 50.70 $\to$ 14.56 & 2.65$\times$ & 2.80$\times$ \\
TabPFN-v3 (53M) & FP32 / INT8 & 202.99 $\to$ 56.08 / 51.73 $\to$ 14.71 & 1.98$\times$ & 2.64$\times$ \\
TabFM (1.64B) & BF16 / INT8 & 3,127.2 $\to$ 822.1 / 1,592.2 $\to$ 438.0 & 2.63$\times$ & 2.51$\times$ \\
\bottomrule
\end{tabular}%
}
\end{table}

Across all four model families on an A100 GPU and an isolated 12-thread AMD EPYC 9655 CPU (Appendix Figure~\ref{fig:row_scaling}), $4\times$ Rondo ($K=2$) consistently accelerates the ICL predictor at every tested context length up to $4{,}096$ rows per side.
End-to-end speedups depend on how much runtime the frozen embedders consume: where ICL dominates total runtime (interleaved TabPFN-2.5), folding yields over $2\times$ end-to-end speedups on both GPU and CPU, whereas embedder-heavy architectures see $1.52\times$ end-to-end CPU gains on narrow tables and $1.14\times$ on wide tables where frozen embedders account for roughly $80\%$ of runtime (Appendix Table~\ref{tab:e2e_latency}).
Finally, because 3-block Rondo ($K=2$) executes only four total ICL layers, it cuts BF16 context KV-cache memory by \textbf{$66.7\%$} natively without KV sharing (Appendix Table~\ref{tab:kv_cache}).
Inference-only context KV freezing reaches the 3-layer floor ($-75.0\%$), but degrades TabArena accuracy by starving cross-sample refinement inside the single-block loop (Appendix Table~\ref{tab:shared_kv}).

\subsection{Cross-Architecture Folding and Component-Wise TabArena Ablation}
\label{sec:cross_arch}

\paragraph{Cross-Architecture Transfer.}
To test transfer beyond TabICLv2, we apply the 6-block $(1,3,2)$ decomposition to \textbf{TabPFN-v3} ($[L_1] + [L_6, L_{11}, L_{16}] + [L_{23}, L_{24}]$, cutting total parameters by $72.5\%$) and \textbf{TabPFN-2.5} ($-74.3\%$) under the same distillation and evaluation protocol.
On TabPFN-v3, this layout follows directly from the 24-layer audit (Appendix~\ref{app:tabpfn_analysis}): $[L_1]$ absorbs the initial norm drop, $[L_6, L_{11}, L_{16}]$ spans the 20-layer stationary core, and the two-block coda preserves the terminal norm ramp and angular rotation.

\paragraph{\revblue{Step Gating and Component Ablations.}}
Table~\ref{tab:cross_ablation} compares four Fold~0 variants across 5-block TabICLv2 and 6-block TabPFN-v3/2.5: \revblue{Row~1 (\texttt{Control}, $K=1$) already includes Prelude-Coda and \texttt{PreCodaGain} without looping, Row~2 removes both gating and \texttt{PreCodaGain}, Row~3 adds unconstrained per-step gating at Fixed $K=3$, and Row~4 uses \newblue{shared sinusoidal step gating} (evaluated at $K=2$ on TabICLv2, where $2.4\times$ peaks earlier, and $K=3$ on TabPFN).
On both decoupled backbones (TabICLv2 and TabPFN-v3), unconstrained per-step gating degrades downstream TabArena Elo below plain looping, whereas sharing $W_\alpha$ across steps under stochastic $K$ training recovers performance while unlocking variable test-time depth.
On interleaved TabPFN-2.5, Fixed $K=3$ slightly edges Adaptive-$K$ ($1391.1$ vs.\ $1372.1$) because fragmented post-norm blocks benefit from fixed-depth specialization, though Adaptive-$K$ retains variable-$K$ inference.
Complementing this, Appendix Table~\ref{tab:randinit_precoda_ablation} ($4\times$ 3-block TabICLv2, Fold~0\newblue{, 38 tasks}) isolates each remaining ingredient directly: pretrained folding beats random-init 3-block distillation on the same \newblue{$16\text{K}$-task} synthetic pool by $+322.3$ Elo ($1672.1$ vs.\ $1349.8$), while \texttt{PreCodaGain} ($+27.1$ Elo over bare $K=1$ Control) and hidden-state MSE ($+13.4$ Elo at $K=2$) each contribute consistent calibration and Elo gains.}

\paragraph{\revblue{Learned Norm-Bridge and Step-Gate Profiles.}}
\revblue{After full-block distillation, learned \texttt{PreCodaGain} settles near unity with fine channelwise re-weighting across pre-norm and post-norm backbones, while staying identically $1.000$ on Sandwich-RMSNorm TabFM whose post-sublayer RMSNorms render pre-coda scaling invariant (exact means and $\|g\|_2$ norms in Appendix Table~\ref{tab:repro_configs}).
Meanwhile, 3-block TabICLv2's learned step gate $\alpha_k$ decays monotonically across the trained horizon ($0.548 \to 0.488 \to 0.413 \to 0.362$ for $k=1\text{--}4$, rebounding slightly at $k=6$), matching the self-damping discovered on TabPFN-v3, TabPFN-2.5, and $1.64\text{B}$ TabFM.}

\paragraph{Compression Depth and Architectural Ceiling.}
Varying unique-block depth within TabPFN-v3 pinpoints the capacity-starvation boundary (Appendix Table~\ref{tab:distill_scaling}).
At $4\times$ (6 blocks), Rondo ($K=2$) achieves the highest absolute global Elo (Appendix Table~\ref{tab:tabarena_elo}); removing one more core block ($4.8\times$, 5 blocks) lowers absolute global Elo slightly, yet starves single-pass $K=1$ Control through $8\text{K}$ steps while Rondo ($K=3$) recovers $30/38$ wins over XGBoost and $+484$ per-backbone Elo.
Finally, interleaved post-norm TabPFN-2.5 marks the architectural boundary: although recurrence lifts it well above its $K=1$ control at both $8\text{K}$ and $16\text{K}$ steps, removing entangled feature-and-sample layers keeps its \newblue{$8\text{K}$-step} ceiling below default XGBoost, confirming decoupled ICL stacks as the practical target for post-training folding.

\begin{table}[t]
\centering
\caption{Component-wise TabArena-v0.1 Elo ablation on Fold~0 (top four rows, 38 tasks, per-backbone tournaments) isolating each architectural addition: non-looped Control ($K=1$), plain weight-tied looping without gating or norm bridge ($K=3$), unconstrained per-step gating (Fixed $K=3$), and \newblue{shared sinusoidal step gating} with stochastic $K \in \{1, 2, 3, 4\}$ (evaluated at $K=2$ for TabICLv2 and $K=3$ for TabPFN). The bottom row reports the 5-fold \newblue{$8\mathrm{K}$-step} global Elo from Appendix Table~\ref{tab:tabarena_elo} (\newblue{190 folds}) for reference (not directly comparable to Fold~0 per-backbone scores).}
\label{tab:cross_ablation}
\resizebox{\linewidth}{!}{%
\begin{tabular}{lrrr}
\toprule
Ablation Stage & TabICLv2 & TabPFN-v3 & TabPFN-2.5 \\
\midrule
Distilled Control ($K=1$, no loop)               & 1614.8 & 1636.8 & 1304.3 \\
Distilled Plain Loop ($K=3$, no Gating/PreCoda)  & 1604.9 & 1622.0 & 1333.8 \\
Distilled Rondo (Fixed $K=3$, unconstrained)     & 1508.1 & 1612.2 & \textbf{1391.1} \\
Distilled Rondo (Adaptive-$K$, Shared Sin.)      & \textbf{1624.8} & \textbf{1701.7} & 1372.1 \\
\midrule
Global 5-fold 8K Rondo (Appendix Table~\ref{tab:tabarena_elo}) & \revblue{1599.4 (5-blk) / \textbf{1677.2} (3-blk)} & \revblue{\textbf{1842.6} ($K=2$)} & \revblue{\textbf{1391.1} ($K=2$)} \\
\bottomrule
\end{tabular}%
}
\end{table}

\subsection{Scaling to 1.64B TabFM: Sandwich-RMSNorm Dynamics and Self-Damping}
\label{sec:tabfm_scaling}
To test whether post-training folding transfers beyond $\le 60\text{M}$ checkpoints to billion-scale predictors, we fold the released $1.64\text{B}$-parameter TabFM v1.0.0 classification checkpoint~\citep{kong2026tabfm,google2026tabfm} (larger than the $400\text{M}$ variant described by \citealt{kong2026tabfm}), where 24 decoupled Sandwich-RMSNorm blocks hold nearly $99\%$ of its weights.
Applying the same $4\times$ $(1,3,2)$ decomposition shrinks the model by $74\%$ to $431\text{M}$ parameters, cutting resident weights from over $3$\,GiB to $822$\,MiB in BF16 ($438$\,MiB in INT8) while accelerating ICL inference by over $2.5\times$ on both A100 GPU and CPU (Table~\ref{tab:quantization}).

\begin{figure}[t]
\centering
\includegraphics[width=\textwidth]{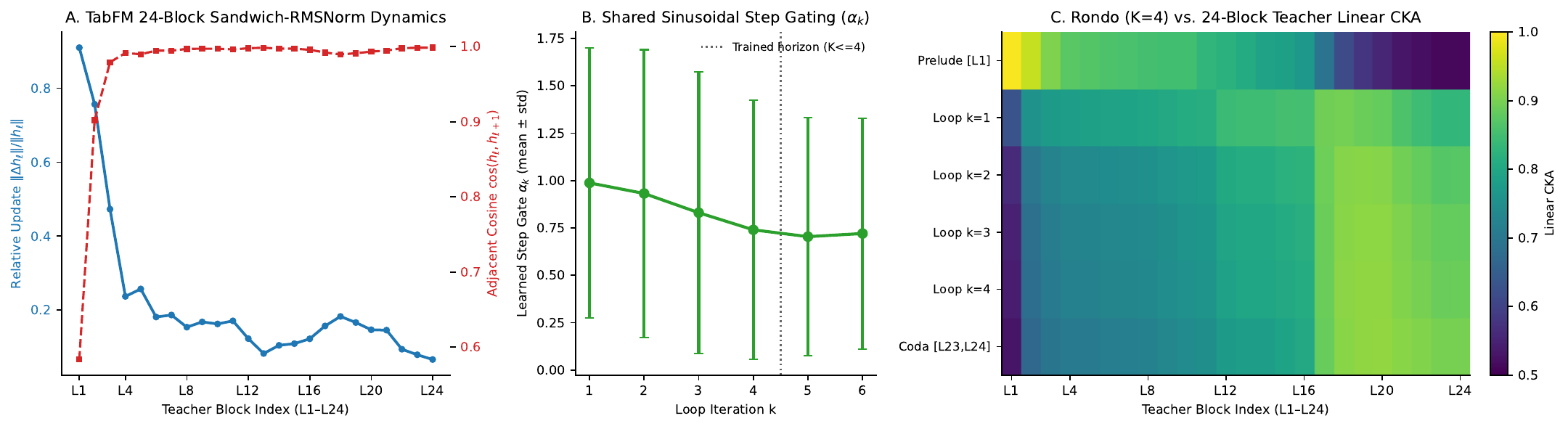}
\caption{Mechanistic analysis of $4\times$ unique-block compressed TabFM (1.64B to 431M) at 8K steps on \texttt{diabetes}. \textbf{A:} Teacher 24-block Sandwich-RMSNorm update ratio and adjacent cosine similarity. \textbf{B:} Self-discovered monotonic damping in \newblue{shared sinusoidal step gating} ($\alpha_k$, mean $\pm$ std across $d=2048$). \textbf{C:} Linear CKA between Rondo ($K=4$) internal states and all 24 teacher blocks.}
\label{fig:tabfm_mechanistic}
\end{figure}

Mechanistically, Figure~\ref{fig:tabfm_mechanistic} shows how TabFM's Sandwich-RMSNorm stack shapes learned recurrence.
After rapid rotational mixing in the first three teacher blocks, the remaining layers settle into a smooth contractive refinement plateau with small relative updates and near-unit adjacent cosine similarity.
Without any hard-coded decay prior, \newblue{shared sinusoidal step gating} autonomously discovers a monotonically damped step schedule across the trained horizon before leveling off past $k=4$, mirroring the self-damping gates learned on TabPFN-v3 and TabPFN-2.5 (Appendix Figure~\ref{fig:tabpfn_heatmaps}).
Across those loop steps, Linear CKA against the full 24-block teacher climbs monotonically into the readout coda.

On TabArena-v0.1 (Table~\ref{tab:tabarena}), $4\times$-folded TabFM Rondo retains over $97\%$ of teacher binary ROC-AUC, substantially improves multiclass calibration over its parameter-matched $K=1$ control, and stays clearly ahead of default XGBoost on both metrics.
Scaling distillation from $2\text{K}$ to $16\text{K}$ steps (Appendix Table~\ref{tab:distill_scaling}), TabFM Rondo improves monotonically at every budget and wins 27 of 38 datasets ($71\%$) against its $K=1$ control at \newblue{$16\text{K}$ steps}.

\subsection{Limitations}
Four practical boundaries scope our findings.
Under lightweight synthetic-prior distillation, $4\times$ folded models still incur a small drop relative to full-depth quantized teachers, so Rondo targets tight memory and CPU latency budgets rather than replacing full-depth quantization when resources permit.
Recurrence is unnecessary under mild pruning where single-pass capacity remains abundant, degrades outside the trained depth horizon ($K \ge 5$), and does not tolerate context KV freezing inside a 1-block loop on TabArena (Appendix Table~\ref{tab:shared_kv}).
Architecturally, although recurrence recovers substantial accuracy on interleaved post-norm TabPFN-2.5, its compressed ceiling stays below default XGBoost at $8\text{K}$ steps, making decoupled predictors the practical target for post-training folding.
Finally, our cross-architecture audit characterizes released checkpoints jointly (where width, pretraining data, and normalization co-vary) and evaluates tabular classification only; controlled pretraining ablations and extensions to regression heads and larger ensembles are left to future work.

\section{Conclusion}
Naive post-training folding of tabular foundation models fails not because their ICL stacks \newblue{evolve too rapidly to share weights}, but because weight-tied recurrence disrupts the unnormalized residual scale expected by the terminal readout layers.
Guided by this norm-ramp diagnosis, Rondo combines a Prelude-Loop-Coda interface, a learned pre-coda norm bridge, and \newblue{shared sinusoidal step gating} distilled from a frozen teacher purely on synthetic priors to fold pretrained checkpoints from $27\text{M}$ to $1.64\text{B}$ parameters on a single GPU without inference-time LoRA adapters.
Across four model families on TabArena-v0.1, our evaluation maps a clear deployment boundary: full quantized teachers remain preferable when memory allows and mild pruning favors a single pass, whereas at $4\times$ compression folded decoupled predictors stay \revblue{within approximately $2.1$ points ($\ge 97.6\%$)} of teacher binary ROC-AUC with strong multiclass calibration, cut weight and KV-cache footprints by over two-thirds, accelerate ICL inference by more than $2.5\times$, and outperform default XGBoost, with recurrence delivering its widest gains under tighter capacity starvation and extended distillation.

\subsubsection*{Broader Impact Statement}
Compressing pretrained tabular foundation models lowers memory and CPU deployment barriers for resource-constrained practitioners without introducing new data privacy risks, as all post-training student distillation updates use synthetic priors only.
Because post-training compression can still introduce small residual shifts in predictive probability calibration relative to full-depth teachers, practitioners should perform domain-specific calibration checks and post-hoc recalibration before deploying folded models in safety-critical or high-stakes settings such as healthcare or credit scoring.

\subsubsection*{Code and Checkpoint Availability}
All training, mechanistic auditing, synthetic-pool generation, and TabArena evaluation scripts, together with configuration files and distilled folded checkpoints, will be released publicly under an open-source license upon publication.

\bibliography{references}
\bibliographystyle{tmlr}

\appendix
\section{Global Bradley-Terry Elo Tournament and Latent Analysis}
\label{app:tabpfn_analysis}

Table~\ref{tab:tabarena_elo} supplements the raw predictive and calibration metrics in Table~\ref{tab:tabarena} with the complete \revblue{22-entry} global Bradley-Terry Elo tournament on 5-fold TabArena-v0.1 (\newblue{190 folds}, anchored at $\mathrm{XGBoost}=1500.0$, 200 bootstrap resamples), together with the strictly non-overlapping 33-dataset Elo refit excluding the five datasets shared with the OpenML development suite.

\begin{table}[htbp]
\centering
\caption{Global Bradley-Terry Elo tournament on 5-fold TabArena-v0.1 (\newblue{190 folds}, matching Table~\ref{tab:tabarena}). Folded models and controls use $8\mathrm{K}$ synthetic distillation steps; quantized teachers and tree baselines require no distillation. Non-Overlap Elo refits the global tournament after excluding the five datasets shared with the OpenML development suite.}
\label{tab:tabarena_elo}
\resizebox{\linewidth}{!}{%
\begin{tabular}{lrrrrr}
\toprule
Model & Bin.\ AUC $\uparrow$ & Multi.\ LL $\downarrow$ & Elo (95\% CI) & Rank & Non-Overlap Elo \\
\midrule
TabFM (24L Teacher, INT8)                      & 0.861 & 0.223 & \revblue{2374.3 [2172.1, 2691.2]} & \revblue{1.97}  & \revblue{2428.7} \\
TabPFN-v3 (24L Teacher, INT8)                  & 0.857 & 0.235 & \revblue{2201.7 [2079.9, 2390.4]} & \revblue{3.32}  & \revblue{2210.6} \\
TabICLv2 (12L Teacher, INT8)                   & 0.856 & 0.237 & \revblue{2144.3 [1994.1, 2361.9]} & \revblue{3.89}  & \revblue{2151.3} \\
TabPFN-2.5 (24L Teacher, INT8)                 & 0.855 & 0.238 & \revblue{2125.1 [2013.7, 2278.1]} & \revblue{4.11}  & \revblue{2121.2} \\
\midrule
TabPFN-v3 Rondo ($K=2$, $4\times$)             & 0.844 & 0.265 & \revblue{1842.6 [1712.0, 1967.6]} & \revblue{8.29}  & \revblue{1818.0} \\
TabPFN-v3 Rondo ($K=3$, $4\times$)             & 0.843 & 0.265 & \revblue{1838.5 [1711.6, 1970.1]} & \revblue{8.37}  & \revblue{1821.3} \\
TabPFN-v3 Control ($K=1$, $4\times$)           & 0.845 & 0.269 & \revblue{1833.0 [1695.9, 1955.1]} & \revblue{8.47}  & \revblue{1801.8} \\
TabPFN-v3 Rondo ($K=3$, $4.8\times$)           & 0.845 & 0.274 & \revblue{1775.1 [1629.8, 1909.3]} & \revblue{9.63}  & \revblue{1739.2} \\
\midrule
3-Block TabICLv2 Rondo ($K=2$, $4\times$)      & 0.835 & 0.272 & \revblue{1677.2 [1557.0, 1822.7]} & \revblue{11.76} & \revblue{1655.8} \\
5-Block TabICLv2 Control ($K=1$, $2.4\times$)  & 0.831 & 0.275 & \revblue{1664.3 [1571.9, 1778.7]} & \revblue{12.05} & \revblue{1646.2} \\
3-Block TabICLv2 Rondo ($K=3$, $4\times$)      & 0.834 & 0.273 & \revblue{1645.7 [1537.7, 1773.0]} & \revblue{12.47} & \revblue{1627.1} \\
3-Block TabICLv2 Control ($K=1$, $4\times$)    & 0.836 & 0.275 & \revblue{1638.8 [1526.6, 1767.2]} & \revblue{12.63} & \revblue{1613.4} \\
5-Block TabICLv2 Rondo ($K=2$, $2.4\times$)    & 0.825 & 0.291 & \revblue{1599.4 [1500.0, 1704.6]} & \revblue{13.53} & \revblue{1594.4} \\
5-Block TabICLv2 Rondo ($K=3$, $2.4\times$)    & 0.823 & 0.343 & \revblue{1546.4 [1439.7, 1656.6]} & \revblue{14.71} & \revblue{1545.1} \\
\midrule
TabFM Rondo ($K=3$, $4\times$, 411M ICL)       & 0.840 & 0.307 & \revblue{1636.5 [1525.8, 1754.1]} & \revblue{12.68} & \revblue{1597.1} \\
TabFM Rondo ($K=2$, $4\times$, 411M ICL)       & 0.840 & 0.309 & \revblue{1614.5 [1503.3, 1738.5]} & \revblue{13.18} & \revblue{1571.2} \\
TabFM Control ($K=1$, $4\times$, 411M ICL)     & 0.837 & 0.342 & \revblue{1563.1 [1422.8, 1694.8]} & \revblue{14.34} & \revblue{1519.9} \\
\midrule
XGBoost (default)                              & 0.827 & 0.316 & 1500.0 [1500.0, 1500.0] & \revblue{15.71} & 1500.0 \\
Random Forest (default)                        & 0.824 & 0.349 & \revblue{1435.8 [1364.9, 1491.8]} & \revblue{17.00} & \revblue{1423.3} \\
\midrule
TabPFN-2.5 Rondo ($K=2$, $4\times$)            & 0.810 & 0.376 & \revblue{1391.1 [1213.8, 1541.6]} & \revblue{17.82} & \revblue{1323.8} \\
TabPFN-2.5 Rondo ($K=3$, $4\times$)            & 0.811 & 0.372 & \revblue{1389.6 [1243.3, 1521.7]} & \revblue{17.84} & \revblue{1321.8} \\
TabPFN-2.5 Control ($K=1$, $4\times$)          & 0.801 & 0.380 & \revblue{1302.1 [1136.9, 1475.6]} & \revblue{19.21} & \revblue{1213.5} \\
\bottomrule
\end{tabular}%
}
\end{table}

\begin{table}[htbp]
\centering
\caption{\revblue{Paired statistical comparison of \newblue{$8\mathrm{K}$-step} Rondo against matched $K=1$ controls across all 38 TabArena-v0.1 tasks (5-fold task means, 2,000 bootstrap resamples for paired Elo 95\% CIs, two-sided Wilcoxon signed-rank $p$-values), Mean Binary Log-Loss across the 30 binary tasks (full teachers: $0.276$--$0.284$; XGBoost: $0.355$), and Binary ECE-15 evaluated on Fold~0 across 25 completed binary tasks (full TabPFN/TabFM teachers: $0.028$--$0.032$; XGBoost: $0.065$).}}
\label{tab:paired_stats}
\resizebox{\linewidth}{!}{%
\begin{tabular}{lrrrrrrr}
\toprule
Comparison (Rondo vs.\ Matched $K=1$ Control) & W / L & Paired Elo (95\% CI) & Wilcoxon $p$ & Bin.\ LL (R) & Bin.\ LL (C) & ECE-15 (R) & ECE-15 (C) \\
\midrule
TabPFN-v3 ($4\times$, $K=2$)       & 19 / 19 & $+0.0$ [$-113.6, +113.6$]  & 0.9201 & 0.300 & 0.300 & 0.036 & -- \\
TabPFN-v3 ($4.8\times$, $K=3$)     & \textbf{37 / 1}  & \textbf{$+627.2$} [$+426.8, +1823.5$] & \textbf{$<0.0001$} & \textbf{0.300} & 0.331 & -- & 0.036 \\
TabICLv2 3-blk ($4\times$, $K=2$)  & 22 / 16 & $+55.3$ [$-55.3, +178.9$]  & 0.3499 & 0.317 & 0.317 & 0.041 & \textbf{0.038} \\
TabICLv2 5-blk ($2.4\times$, $K=2$) & 13 / 25 & $-113.6$ [$-229.6, +0.0$]  & 0.0169 & 0.351 & \textbf{0.333} & 0.052 & \textbf{0.041} \\
TabFM 1.64B ($4\times$, $K=3$)     & \textbf{26 / 12} & \textbf{$+134.3$} [$+18.3, +259.3$] & \textbf{0.0057} & \textbf{0.306} & 0.321 & \textbf{0.032} & 0.043 \\
TabPFN-2.5 ($4\times$, $K=3$)      & \textbf{26 / 12} & \textbf{$+134.3$} [$+18.3, +258.5$] & \textbf{0.0024} & \textbf{0.356} & 0.365 & 0.042 & \textbf{0.037} \\
\bottomrule
\end{tabular}%
}
\end{table}

\begin{table}[htbp]
\centering
\caption{\revblue{12-dataset OpenML development progression isolating the synthetic distillation recipe on 5-block TabICLv2 ($70/30$ split, seeds $\{42, 123\}$): unfiltered mixed-SCM at $B=1$, clean MLP-SCM only, adding teacher quality filtering and $B=8$ student batching, and adding the two-stage context curriculum ($n \in [128, 3072]$) with \newblue{shared sinusoidal step gating} (Table~\ref{tab:dev_gate}).}}
\label{tab:recipe_ablation}
\begin{tabular}{lrrr}
\toprule
Distillation Recipe Stage (12 OpenML Dev) & Acc.\ $\uparrow$ & ROC-AUC $\uparrow$ & Log-Loss $\downarrow$ \\
\midrule
Unfiltered mixed-SCM ($B=1$)                       & 0.8003 & 0.8591 & 0.4483 \\
Clean MLP-SCM only ($6\text{K}$ steps)             & 0.8452 & 0.9016 & 0.3295 \\
+ Teacher filtering \& $B=8$ accum.\ ($6\text{K}$) & 0.8611 & 0.9040 & 0.3072 \\
+ Two-stage context curriculum \& Sin.\ Gating ($8\text{K}$) & \textbf{0.8667} & \textbf{0.9077} & \textbf{0.2934} \\
\bottomrule
\end{tabular}
\end{table}

\begin{table}[htbp]
\centering
\caption{\revblue{Pretrained folding vs.\ random initialization, hidden-state MSE ($\lambda_{\mathrm{hid}}$), and \texttt{PreCodaGain} isolation on $4\times$ 3-block TabICLv2 ($8\mathrm{K}$ steps, TabArena-v0.1 Fold~0, \newblue{38 tasks}; per-backbone Elo anchored at $\mathrm{XGBoost}=1500.0$).}}
\label{tab:randinit_precoda_ablation}
\resizebox{\linewidth}{!}{%
\begin{tabular}{lrrrrr}
\toprule
3-Block TabICLv2 Variant ($8\text{K}$ Steps) & Fold-0 Elo $\uparrow$ & Bin.\ AUC $\uparrow$ & Multi.\ LL $\downarrow$ & Acc.\ $\uparrow$ & Win vs.\ XGB \\
\midrule
Pretrained Rondo ($K=2$, full: $\lambda_{\mathrm{hid}}=0.1$, +\texttt{PreCodaGain}) & \textbf{1672.1} & 0.8373 & \textbf{0.2736} & 0.8717 & \textbf{25 / 38} \\
Pretrained Rondo ($K=3$, KL-only: $\lambda_{\mathrm{hid}}=0$)                       & 1670.6 & 0.8374 & \textbf{0.2736} & 0.8718 & \textbf{25 / 38} \\
Pretrained Rondo ($K=2$, KL-only: $\lambda_{\mathrm{hid}}=0$)                       & 1658.7 & \textbf{0.8375} & 0.2762 & \textbf{0.8726} & \textbf{25 / 38} \\
Pretrained Control ($K=1$, +\texttt{PreCodaGain})                                   & 1580.8 & \textbf{0.8375} & 0.2782 & 0.8720 & \textbf{25 / 38} \\
Pretrained Control ($K=1$, no \texttt{PreCodaGain})                                 & 1553.7 & 0.8371 & 0.2803 & 0.8712 & \textbf{25 / 38} \\
XGBoost (default)                                                                   & 1500.0 & 0.8292 & 0.2957 & 0.8729 & Ref.\ (anchor) \\
Random-Init Rondo ($K=2$, 3 ICL blocks from scratch)                                & 1349.8 & 0.8212 & 0.2938 & 0.8641 & 14 / 38 \\
\bottomrule
\end{tabular}%
}
\end{table}

\begin{table}[htbp]
\centering
\caption{Layer-wise pre-norm diagnostics of the 12-layer TabICLv2 ICL predictor averaged across six OpenML datasets (Layer~12 is terminal, so adjacent $l \to l+1$ transitions do not exist).}
\label{tab:two_regime}
\begin{tabular}{rrrrr}
\toprule
Layer $l$ & $\|\Delta h_l\|/\|h_l\|$ & $\|h_{\mathrm{out}}\|$ & Adj.\ CKA $(l,l+1)$ & Adj.\ Cosine $(l,l+1)$ \\
\midrule
1  & 0.7223 & 18.25 & 0.9633 & 0.7566 \\
2  & 0.6857 & 17.52 & 0.9801 & 0.8702 \\
3  & 0.5052 & 17.23 & 0.9607 & 0.8558 \\
4  & 0.5258 & 16.53 & 0.9624 & 0.8717 \\
5  & 0.6312 & 20.98 & 0.9690 & 0.8675 \\
6  & 0.5095 & 20.86 & 0.9837 & 0.8944 \\
7  & 0.4569 & 20.69 & 0.9680 & 0.8519 \\
8  & 0.5349 & 19.95 & 0.9535 & 0.7615 \\
\midrule
9  & 1.0213 & 30.87 & 0.9526 & 0.7678 \\
10 & 0.7948 & 38.26 & 0.9733 & 0.7463 \\
11 & 1.0479 & 59.65 & 0.9910 & 0.6029 \\
12 & 1.1311 & 81.80 & --     & --     \\
\bottomrule
\end{tabular}
\end{table}

\begin{figure}[htbp]
\centering
\includegraphics[width=0.94\textwidth]{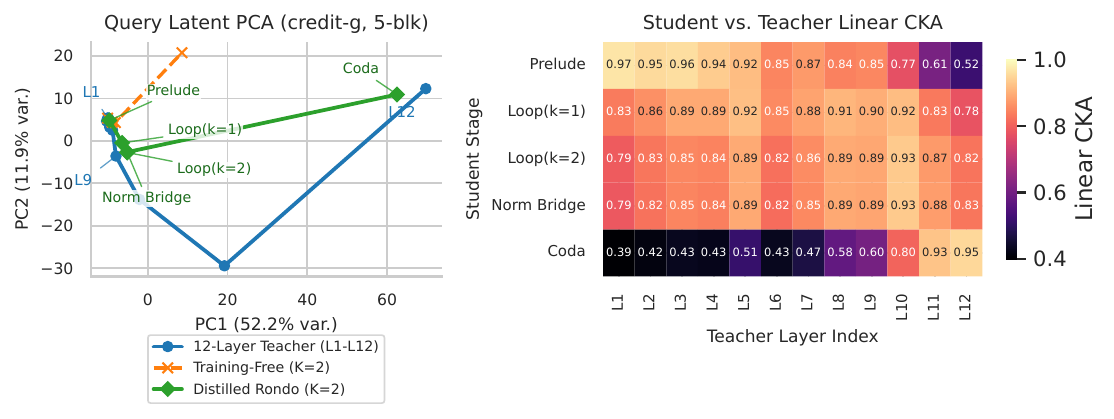}
\caption{5-block ($2.4\times$) TabICLv2 Rondo (\newblue{$8\mathrm{K}$ steps}, $K=2$, \newblue{shared sinusoidal step gating}) query-row latent PCA trajectory and layerwise Linear CKA on OpenML \textit{credit-g} (counterpart to 3-block Figure~\ref{fig:latent_pca}), restoring terminal alignment with teacher $L_{12}$ to $0.952$ Linear CKA.}
\label{fig:latent_pca_5block}
\end{figure}

To clarify why decoupled pre-norm \textbf{TabPFN-v3} retains a higher absolute post-folding ceiling while $4\times$ non-looped pruning drops interleaved post-norm \textbf{TabPFN-2.5} steeply before recursion recovers \revblue{$+89.0$} Elo in the global \newblue{$8\text{K}$-step} tournament (Section~\ref{sec:cross_arch}), we repeat our mechanistic layer audit and query-row latent trajectory analysis across all 24 layers of both backbones.

\begin{figure}[htbp]
\centering
\includegraphics[width=0.94\textwidth]{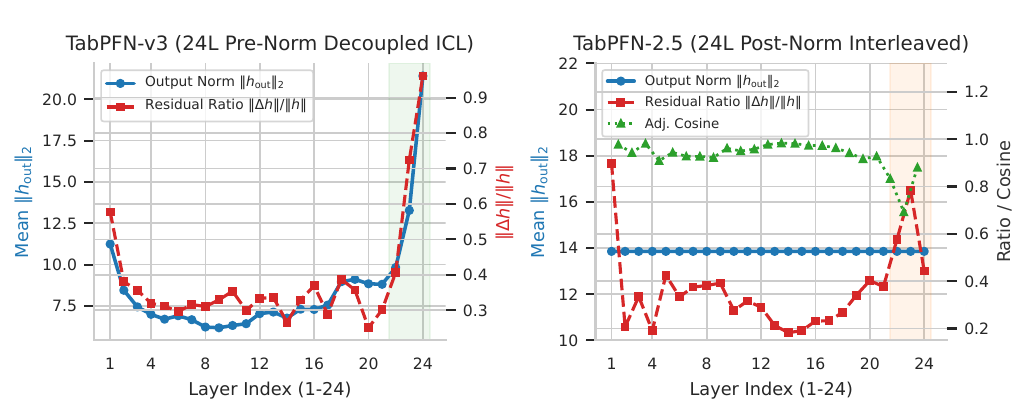}
\caption{24-layer mechanistic diagnostics for \textbf{TabPFN-v3} (left, pre-norm decoupled ICL blocks) and \textbf{TabPFN-2.5} (right, post-norm interleaved layers) averaged across the six OpenML audit datasets. Shaded regions mark the late coda layers (Layers~22--24).}
\label{fig:tabpfn_mechanistic}
\end{figure}

Figure~\ref{fig:tabpfn_mechanistic} reveals that \textbf{TabPFN-v3} exhibits the same two-regime pre-norm signature observed in TabICLv2: hidden-state norms remain stable through the early and middle layers before ramping sharply in the final coda (Layers~22--24).
Consequently, isolating a dedicated prelude and coda around a 3-block loop preserves the norm-ramp interface.
By contrast, \textbf{TabPFN-2.5} applies non-affine post-norm layers that clamp $\|h_{\text{out}}\|_2$ flat at every depth while interleaving per-feature and per-sample attention, accompanied by a sharp residual-ratio spike and adjacent-layer cosine dip in Layers~22--24.

\begin{figure}[htbp]
\centering
\includegraphics[width=0.78\textwidth]{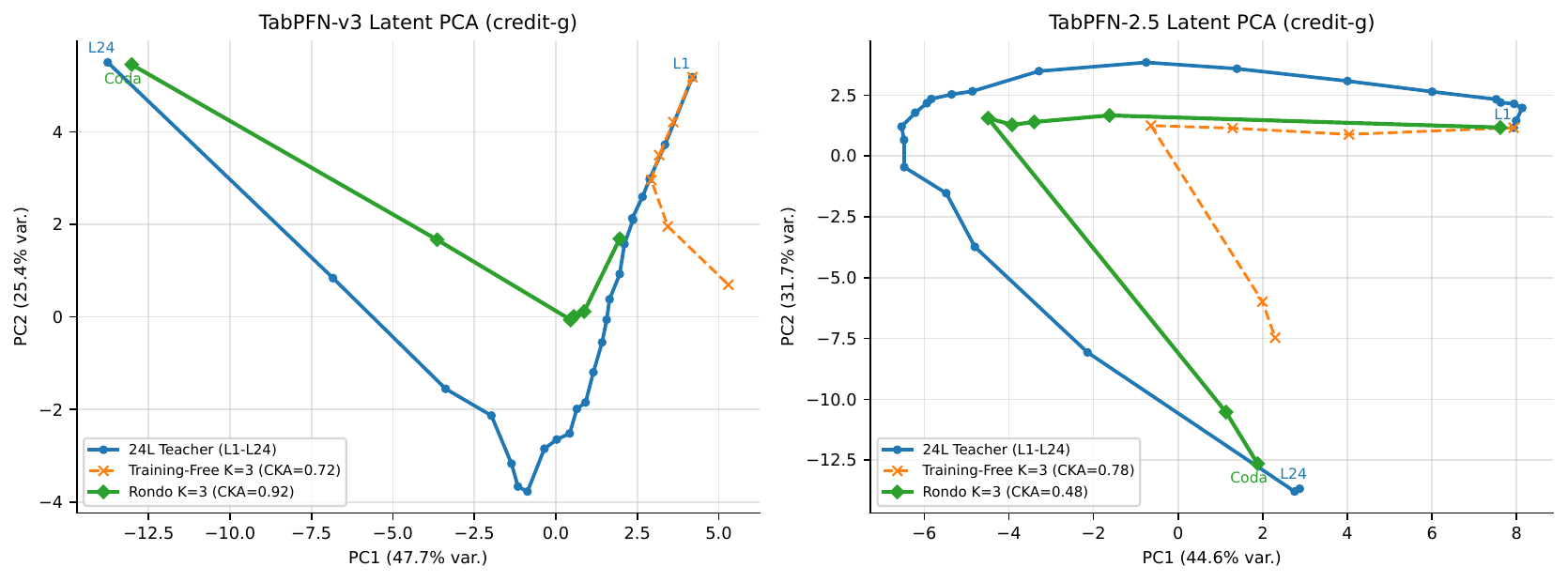}
\caption{Query-row latent PCA trajectories on OpenML \textit{credit-g} (ID~31) for \textbf{TabPFN-v3} (left) and \textbf{TabPFN-2.5} (right), comparing the 24-layer teacher ($L_1$--$L_{24}$) against training-free $K=3$ and distilled Rondo ($K=3$) via Linear CKA against teacher $L_{24}$.}
\label{fig:tabpfn_latent}
\end{figure}

\begin{figure}[htbp]
\centering
\includegraphics[width=0.81\textwidth]{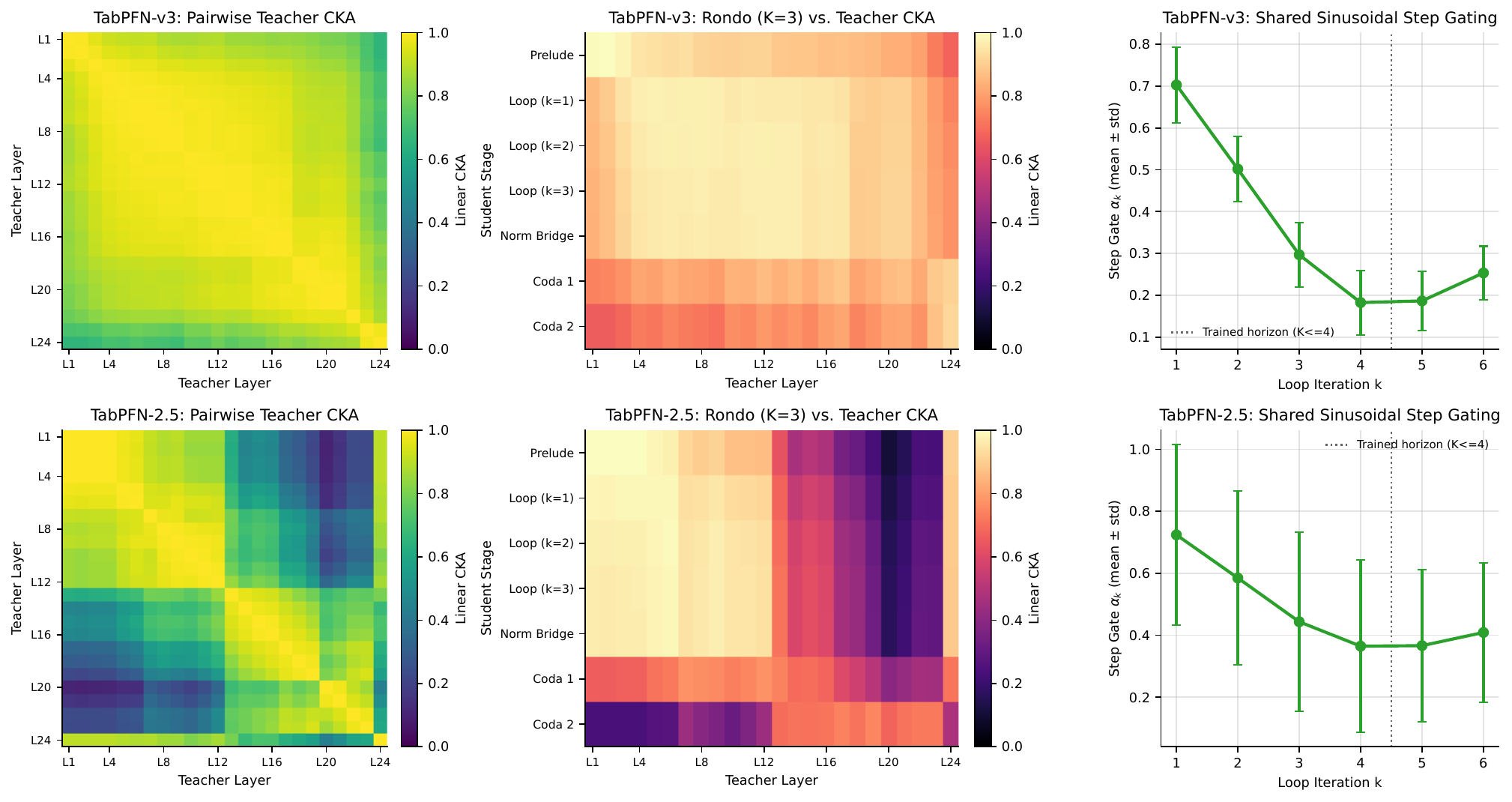}
\caption{Layer-wise CKA and step-gating profiles on OpenML \textit{credit-g} for \textbf{TabPFN-v3} (top) and \textbf{TabPFN-2.5} (bottom): pairwise 24-layer teacher Linear CKA (left), distilled Rondo ($K=3$) stage vs.\ teacher layer Linear CKA (middle), and learned \newblue{shared sinusoidal step gating} $\alpha_k$ (right).}
\label{fig:tabpfn_heatmaps}
\end{figure}

Figure~\ref{fig:tabpfn_latent} projects the layer-wise query-row representations onto the top two principal components of the 24-layer teacher trajectory.
On decoupled pre-norm \textbf{TabPFN-v3}, Rondo closely restores terminal alignment with the teacher's final layer.
On interleaved post-norm \textbf{TabPFN-2.5}, by contrast, removing three-quarters of the interleaved blocks leaves a much wider terminal alignment gap at $8\text{K}$ steps, explaining why TabPFN-2.5 trails TabPFN-v3 at matched budgets and requires extended $16\text{K}$-step distillation to realize its largest gains.
\revblue{Note that in Figure~\ref{fig:tabpfn_latent} (right), Training-Free $K=3$ shows higher Linear CKA against teacher $L_{24}$ ($0.78$) than distilled Rondo $K=3$ ($0.48$) despite far lower downstream accuracy: as Figure~\ref{fig:tabpfn_heatmaps} (bottom-left and bottom-middle) shows, TabPFN-2.5's final post-norm block $L_{24}$ executes an abrupt readout rotation away from $L_{13}$--$L_{23}$, so keeping untouched $L_{24}$ weights preserves superficial CKA with $L_{24}$ whereas logit-distilled Rondo aligns its Coda with $L_{13}$--$L_{23}$ ($\approx 0.70$--$0.75$ CKA) to match teacher predictions directly.}

Figure~\ref{fig:tabpfn_heatmaps} exposes both the architectural block-structure contrast and a universal gating pattern.
In \textbf{TabPFN-v3} (top), the 24 teacher layers form a globally coherent high-CKA manifold, whereas in \textbf{TabPFN-2.5} (bottom) interleaved feature and sample attention fragments early layers into disjoint block-diagonal stages.
Crucially, on the right panels, both backbones autonomously learn a monotonically decaying step-size schedule across the trained horizon, matching the self-damping behavior observed on $1.64\text{B}$ TabFM (Figure~\ref{fig:tabfm_mechanistic}) and rebounding slightly outside the trained horizon ($k \ge 5$).

\section{Extended Scaling, Test-Time Compute, and Deployment Analyses}
\label{app:extended_results}

This appendix details distillation step-budget scaling (\newblue{$2\text{K}\to 4\text{K}\to 8\text{K}\to 16\text{K}$ steps}), test-time depth extrapolation ($K=1\text{--}8$), quantized Pareto trade-offs, adaptive early exit, and KV-cache ablations.

\begin{figure}[htbp]
\centering
\includegraphics[width=0.96\textwidth]{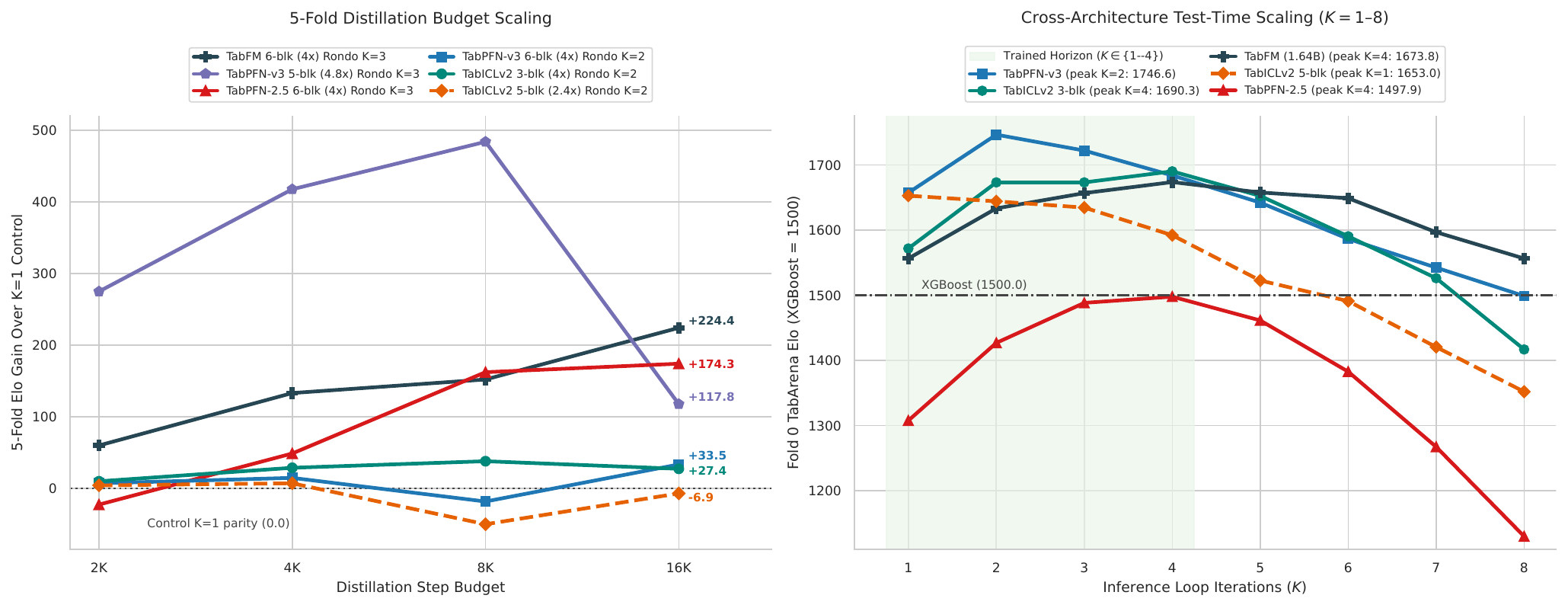}
\caption{Left: Five-fold Elo gain over the separately distilled $K=1$ control across distillation \newblue{step budgets ($2\mathrm{K} \to 16\mathrm{K}$ steps)}, within each backbone and topology (Table~\ref{tab:distill_scaling}). The dotted line marks parity. Right: Fold~0 test-time loop scaling ($K=1$--$8$) across all five architectures (\newblue{38 tasks} each, per-backbone tournaments).}
\label{fig:scaling_and_tts}
\end{figure}

\paragraph{Distillation Step-Budget Scaling (\newblue{$2\text{K} \to 4\text{K} \to 8\text{K} \to 16\text{K}$ steps}).}
Table~\ref{tab:distill_scaling} compares per-backbone step-budget scaling across all 190 folds (each backbone rated in its own tournament, so scores are not directly comparable to the global tournament in Appendix Table~\ref{tab:tabarena_elo}).
On TabICLv2, mild $2.4\times$ pruning (5 blocks) causes Rondo ($K=2$) to peak at $4\text{K}$ steps before degrading steadily as the abundant core over-distills on the synthetic pool; at $4\times$ (3 blocks), by contrast, Rondo ($K=2$) scales monotonically through \newblue{$16\text{K}$ steps} and beats parameter-matched Control at every budget.
At $4.8\times$ on TabPFN-v3, Rondo scales steadily from $2\text{K}$ to $16\text{K}$ steps and remains ahead of Control at every budget (with single-pass Control exhibiting delayed convergence between $8\text{K}$ and \newblue{$16\text{K}$ steps} under the same $3\times 10^{-5}$ block learning rate), while interleaved post-norm TabPFN-2.5 improves monotonically through \newblue{$16\text{K}$ steps}, where recurrence surpasses default XGBoost in its per-backbone tournament.
Finally, on $1.64\text{B}$ TabFM ($4\times$), Rondo ($K=3$) scales monotonically across every budget and consistently beats its parameter-matched control.

\begin{table}[htbp]
\centering
\caption{5-fold TabArena-v0.1 step-budget scaling (\newblue{$2\mathrm{K}$ to $16\mathrm{K}$ steps}) for \newblue{shared sinusoidal step gating} models in separate per-backbone tournaments (\newblue{190 folds}; Elo values are comparable within each backbone block only, not against the global tournament in Appendix Table~\ref{tab:tabarena_elo}). The 16K Non-Overlap column refits each \newblue{$16\mathrm{K}$-step} checkpoint after excluding the five development datasets.}
\label{tab:distill_scaling}
\resizebox{\linewidth}{!}{%
\begin{tabular}{llrrrrr}
\toprule
Backbone & Variant & 2K Steps & 4K Steps & 8K Steps & 16K Steps & 16K Non-Overlap \\
\midrule
TabICLv2 3-blk ($4\times$) & Control ($K=1$) & 1564.6 & 1641.3 & 1685.4 & 1714.8 & 1677.8 \\
TabICLv2 3-blk ($4\times$) & Rondo ($K=2$)   & 1574.6 & 1670.2 & 1723.4 & 1742.3 & 1700.9 \\
TabICLv2 3-blk ($4\times$) & Rondo ($K=3$)   & 1637.2 & 1672.9 & 1663.3 & 1700.7 & 1671.3 \\
\midrule
TabICLv2 5-blk ($2.4\times$) & Control ($K=1$) & 1659.4 & 1659.4 & 1650.8 & 1533.7 & 1500.0 \\
TabICLv2 5-blk ($2.4\times$) & Rondo ($K=2$)   & 1663.7 & 1666.5 & 1600.8 & 1526.7 & 1509.5 \\
TabICLv2 5-blk ($2.4\times$) & Rondo ($K=3$)   & 1599.4 & 1574.8 & 1529.5 & 1468.0 & 1442.7 \\
\midrule
TabPFN-v3 6-blk ($4\times$) & Control ($K=1$) & 1588.3 & 1716.0 & 1787.8 & 1850.6 & 1817.8 \\
TabPFN-v3 6-blk ($4\times$) & Rondo ($K=2$)   & 1595.4 & 1730.8 & 1769.5 & 1884.1 & 1861.6 \\
TabPFN-v3 6-blk ($4\times$) & Rondo ($K=3$)   & 1587.5 & 1717.5 & 1741.1 & 1844.8 & 1814.0 \\
\midrule
TabPFN-v3 5-blk ($4.8\times$) & Control ($K=1$) & 1388.0 & 1357.6 & 1367.1 & 1813.7 & 1744.4 \\
TabPFN-v3 5-blk ($4.8\times$) & Rondo ($K=2$)   & 1606.8 & 1715.4 & 1832.3 & 1933.7 & 1886.0 \\
TabPFN-v3 5-blk ($4.8\times$) & Rondo ($K=3$)   & 1663.1 & 1775.5 & 1851.4 & 1931.5 & 1878.5 \\
\midrule
TabPFN-2.5 6-blk ($4\times$) & Control ($K=1$) & \textbf{1273.0} & 1295.6 & 1323.7 & 1464.8 & 1455.7 \\
TabPFN-2.5 6-blk ($4\times$) & Rondo ($K=2$)   & 1243.0 & 1325.2 & 1445.4 & 1581.5 & 1565.0 \\
TabPFN-2.5 6-blk ($4\times$) & Rondo ($K=3$)   & 1250.4 & \textbf{1344.4} & \textbf{1486.1} & \textbf{1639.1} & \textbf{1651.4} \\
\midrule
TabFM 6-blk ($4\times$) & Control ($K=1$) & 1509.1 & 1546.1 & 1569.2 & 1564.9 & 1528.1 \\
TabFM 6-blk ($4\times$) & Rondo ($K=2$)   & 1566.3 & 1648.9 & 1700.9 & 1738.6 & 1712.3 \\
TabFM 6-blk ($4\times$) & Rondo ($K=3$)   & 1569.2 & 1679.4 & 1721.4 & \textbf{1789.2} & \textbf{1748.7} \\
\bottomrule
\end{tabular}%
}
\end{table}

\begin{table}[htbp]
\centering
\caption{Test-time loop scaling ($K=1$--$8$) on TabArena-v0.1 Fold~0 (\newblue{38 tasks} per backbone), with a separate XGBoost-anchored tournament per backbone.}
\label{tab:test_time_scaling}
\resizebox{\textwidth}{!}{%
\begin{tabular}{lrrrrr}
\toprule
Loop Iterations ($K$) & TabICLv2 3-blk & TabICLv2 5-blk & TabPFN-v3 & TabPFN-2.5 & TabFM (1.64B) \\
\midrule
$K=1$ (in-horizon)     & 1571.8 & \textbf{1653.0} & 1657.4 & 1307.7 & 1556.5 \\
$K=2$ (in-horizon)     & 1673.3 & 1644.3 & \textbf{1746.6} & 1426.9 & 1633.4 \\
$K=3$ (in-horizon)     & 1673.3 & 1634.7 & 1722.2 & 1488.4 & 1656.9 \\
$K=4$ (in-horizon)     & \textbf{1690.3} & 1592.2 & 1684.0 & \textbf{1497.9} & \textbf{1673.8} \\
\midrule
$K=5$ (out-of-horizon) & 1652.6 & 1522.7 & 1642.3 & 1461.4 & 1657.9 \\
$K=6$ (out-of-horizon) & 1590.6 & 1491.1 & 1586.6 & 1382.7 & 1649.0 \\
$K=7$ (out-of-horizon) & 1526.3 & 1420.6 & 1542.5 & 1267.2 & 1596.9 \\
$K=8$ (out-of-horizon) & 1416.8 & 1352.0 & 1498.9 & 1129.9 & 1556.5 \\
\bottomrule
\end{tabular}%
}
\end{table}

\begin{figure}[htbp]
\centering
\begin{subfigure}[b]{0.53\textwidth}
\centering
\includegraphics[width=\textwidth]{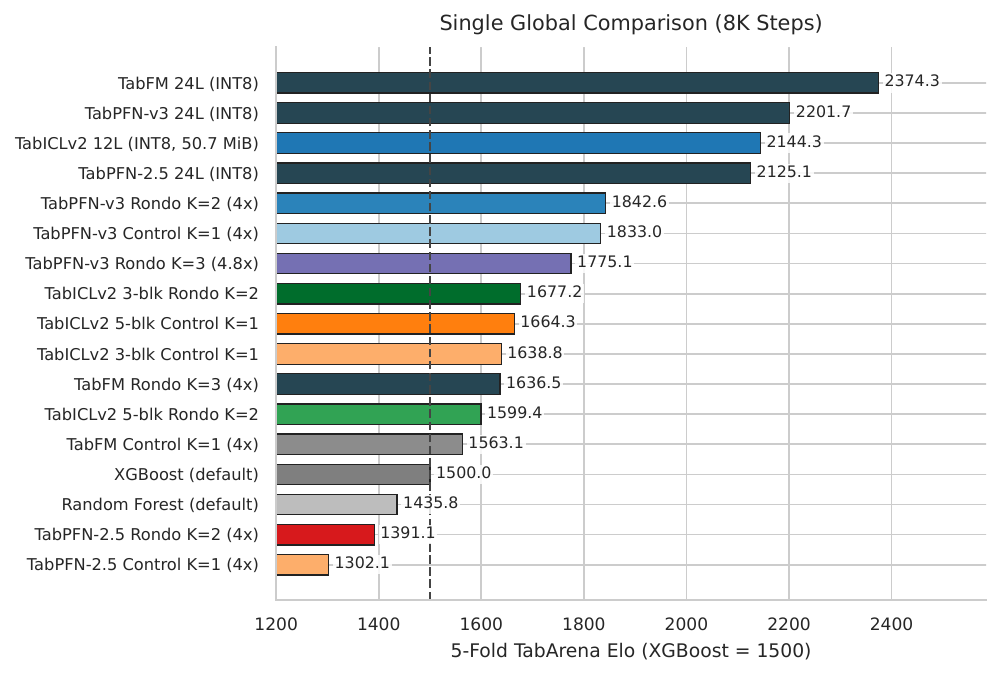}
\caption{5-fold Pareto Elo ($\mathrm{XGBoost}=1500.0$).}
\label{fig:quantized_pareto_a}
\end{subfigure}
\hfill
\begin{subfigure}[b]{0.45\textwidth}
\centering
\includegraphics[width=\textwidth]{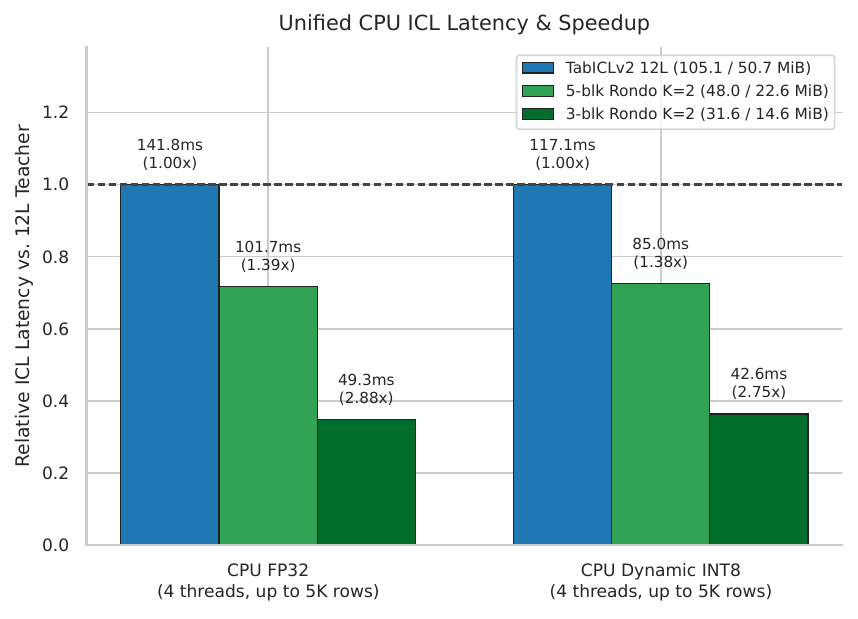}
\caption{TabICLv2 ICL latency (FP32/INT8, 4 CPU threads, up to 5K rows).}
\label{fig:quantized_pareto_b}
\end{subfigure}
\caption{5-fold Pareto Elo (matching Appendix Table~\ref{tab:tabarena_elo}) and unified CPU ICL latency speedup (matching Table~\ref{tab:quantization}, 4 CPU threads, up to $5{,}000$ rows).}
\label{fig:quantized_pareto}
\end{figure}

\paragraph{Quantized Pareto Trade-offs.}
Figure~\ref{fig:quantized_pareto} pairs the global 5-fold Elo ranking with CPU ICL latency (Table~\ref{tab:quantization}).
While full-depth quantized teachers lead in Elo, $4\times$ unique-block compressed 3-block TabICLv2 Rondo ($K=2$, $14.56$\,MiB INT8) delivers a $2.75\times$ INT8 CPU ICL speedup while outperforming 3-block Control, 5-block Control, 5-block Rondo, and default XGBoost in point-estimate Elo.

\paragraph{Inference-Only Shared KV-Cache.}
Rather than recomputing context keys, values, and MLPs on every loop iteration, Rondo supports freezing context $(K_{\text{ctx}}, V_{\text{ctx}})$ after iteration $k = k_f$ and advancing only query states $z_{\text{qry}}$ for $k > k_f$.
Table~\ref{tab:shared_kv} evaluates this trade-off on 3-block ($4\times$) TabICLv2.
On OpenML development datasets, freezing context KV cuts cache memory and CPU latency while largely preserving ROC-AUC.
On TabArena-v0.1 Fold~0, however, freezing context KV inside a single-block loop noticeably degrades accuracy and Elo (dropping over $100$ Elo points) because removing context-row refinement inside a 1-block loop starves cross-sample mixing.
Since standard 3-block Rondo ($K=2$) already cuts KV-cache by two-thirds natively, unshared recurrence is preferable at $4\times$ compression.

\begin{table}[htbp]
\centering
\caption{Entropy-gated adaptive early exit across all 38 TabArena-v0.1 Fold~0 tasks (3-block TabICLv2).}
\label{tab:early_exit}
\begin{tabular}{rrrrrr}
\toprule
$\tau_{\mathrm{ent}}$ & Avg.\ $\bar{K}$ & Accuracy & Mean AUC & Bin.\ AUC & Multi.\ LL \\
\midrule
0.05 & 3.76 & 0.8680 & 0.8456 & 0.8368 & 0.2779 \\
0.10 & 3.61 & 0.8692 & 0.8462 & 0.8376 & 0.2786 \\
0.15 & 3.37 & 0.8692 & 0.8475 & 0.8368 & 0.2842 \\
0.25 & 2.66 & 0.8686 & 0.8474 & 0.8367 & 0.2840 \\
0.35 & 2.26 & 0.8722 & 0.8478 & 0.8372 & 0.2849 \\
0.50 & 1.87 & 0.8717 & 0.8474 & 0.8371 & 0.2878 \\
\bottomrule
\end{tabular}
\end{table}

\begin{table}[htbp]
\centering
\caption{TabICLv2 context KV-cache per estimator (MiB). Each cached layer stores a 512-element key and value per training row in BF16. The payload is $2 \times 512 \times 2\,N_{\mathrm{train}} L / 2^{20}$\,MiB for $L$ cached layers. Savings are relative to the 12-layer teacher, excluding weights, workspace, and allocator overhead.}
\label{tab:kv_cache}
\begin{tabular}{lrrrrr}
\toprule
Configuration & Layers & Saving & 500 rows & 2,000 rows & 5,000 rows \\
\midrule
TabICLv2 (12-block)                 & 12 &  0.0\% & 11.72 & 46.88 & 117.19 \\
5-Block Rondo ($K=3$)               & 11 &  8.3\% & 10.74 & 42.97 & 107.42 \\
5-Block Rondo ($K=2$)               &  8 & 33.3\% &  7.81 & 31.25 &  78.13 \\
5-Block Shared-KV ($K=2/3, k_f=0$)  &  5 & 58.3\% &  4.88 & 19.53 &  48.83 \\
5-Block Control ($K=1$)             &  5 & 58.3\% &  4.88 & 19.53 &  48.83 \\
\midrule
3-Block Rondo ($K=3$)               &  5 & 58.3\% &  4.88 & 19.53 &  48.83 \\
3-Block Rondo ($K=2$)               &  4 & 66.7\% &  3.91 & 15.63 &  39.06 \\
3-Block Shared-KV ($K=2/3, k_f=0$)  &  3 & 75.0\% &  2.93 & 11.72 &  29.30 \\
3-Block Control ($K=1$)             &  3 & 75.0\% &  2.93 & 11.72 &  29.30 \\
\bottomrule
\end{tabular}
\end{table}

\begin{figure}[htbp]
\centering
\includegraphics[width=\textwidth]{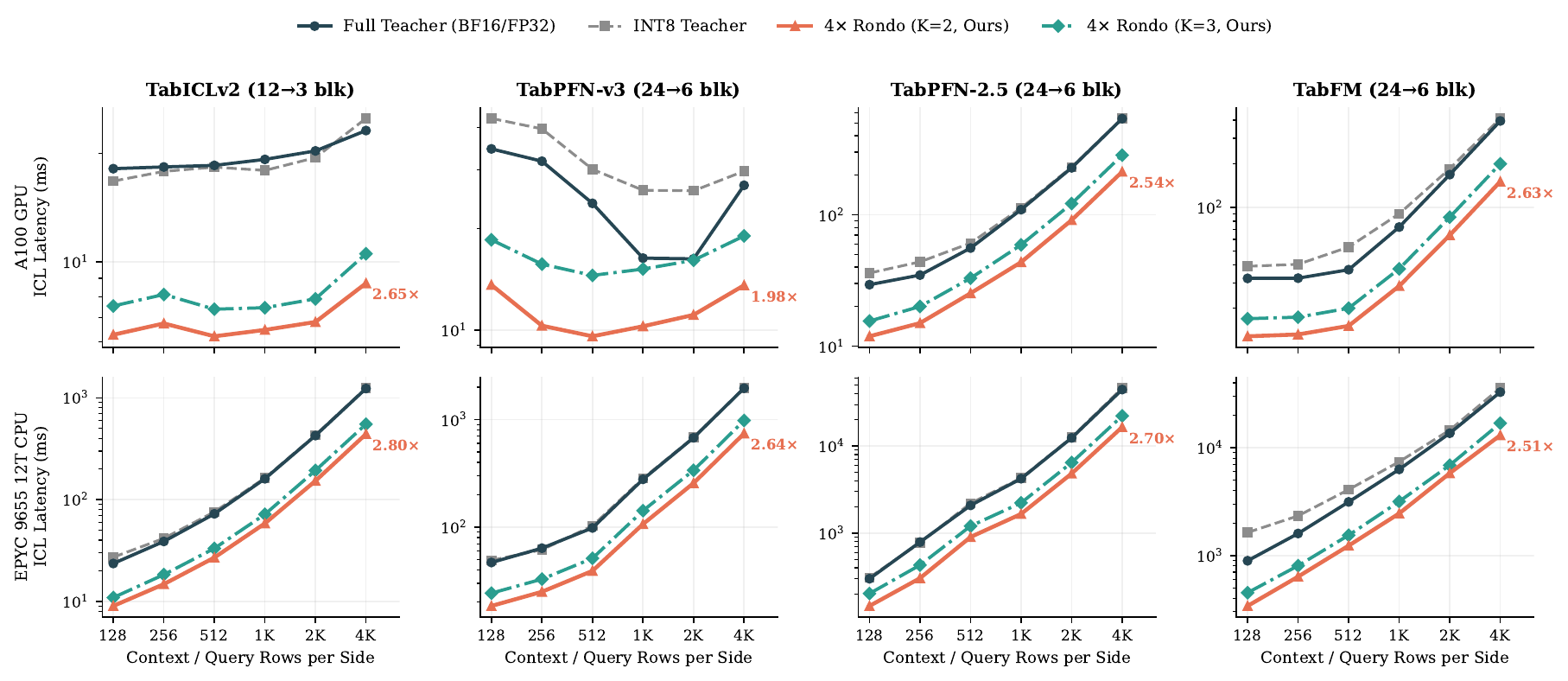}
\caption{Cross-architecture ICL-predictor latency scaling across context/query sizes ($128$--$4{,}096$ rows/side, $F=128$, $n_{\mathrm{est}}=1$) on an NVIDIA A100 GPU (top) and an isolated 12-thread AMD EPYC 9655 CPU (bottom). End-of-line annotations show $4\times$ Rondo ($K=2$) speedup over the full teacher at $4{,}096$ rows/side.}
\label{fig:row_scaling}
\end{figure}

\begin{table}[htbp]
\centering
\caption{End-to-end (\texttt{col\_embedder} + \texttt{row\_interactor} + ICL predictor) vs.\ ICL-only median latency (ms) on synthetic $N_{\mathrm{train}}=1{,}000$, $N_{\mathrm{test}}=1{,}000$ tables at narrow ($F=10$) and wide ($F=50$) widths (4 CPU threads; GPU BF16 on RTX~3060).}
\label{tab:e2e_latency}
\resizebox{\linewidth}{!}{%
\begin{tabular}{llrrrrrr}
\toprule
Setting & Model & \multicolumn{3}{c}{Narrow ($F=10$)} & \multicolumn{3}{c}{Wide ($F=50$)} \\
\cmidrule(lr){3-5}\cmidrule(lr){6-8}
 & & E2E (ms) & ICL (ms) & Embed (ms) & E2E (ms) & ICL (ms) & Embed (ms) \\
\midrule
CPU INT8 ($n_{\mathrm{est}}=1$) & 12L Teacher         & 486.7 ($1.00\times$) & 262.2 ($1.00\times$) & 225.2 & 1384.9 ($1.00\times$) & 261.1 ($1.00\times$) & 1122.9 \\
CPU INT8 ($n_{\mathrm{est}}=1$) & 3-blk Rondo ($K=2$) & \textbf{320.0} ($1.52\times$) & 95.5 ($2.75\times$)  & 224.5 & \textbf{1212.2} ($1.14\times$) & 95.6 ($2.73\times$)  & 1117.5 \\
CPU INT8 ($n_{\mathrm{est}}=1$) & 3-blk Ctrl ($K=1$)  & 294.0 ($1.66\times$) & 68.8 ($3.81\times$)  & 226.0 & 1199.7 ($1.15\times$) & 69.4 ($3.76\times$)  & 1130.4 \\
\midrule
CPU INT8 ($n_{\mathrm{est}}=8$) & 12L Teacher         & 4836.9 ($1.00\times$) & 2452.2 ($1.00\times$) & 2384.6 & 11570.9 ($1.00\times$) & 2491.0 ($1.00\times$) & 9076.6 \\
CPU INT8 ($n_{\mathrm{est}}=8$) & 3-blk Rondo ($K=2$) & \textbf{3353.1} ($1.44\times$) & 965.0 ($2.54\times$)  & 2381.7 & \textbf{10103.9} ($1.15\times$) & 980.0 ($2.54\times$)  & 9123.9 \\
CPU INT8 ($n_{\mathrm{est}}=8$) & 3-blk Ctrl ($K=1$)  & 3051.1 ($1.59\times$) & 654.9 ($3.74\times$)  & 2396.3 & 9831.4 ($1.18\times$)  & 660.8 ($3.77\times$)  & 9165.0 \\
\midrule
GPU BF16 ($n_{\mathrm{est}}=8$) & 12L Teacher         & 250.4 ($1.00\times$) & 93.6 ($1.00\times$)  & 154.6 & 548.9 ($1.00\times$) & 96.0 ($1.00\times$)  & 454.7 \\
GPU BF16 ($n_{\mathrm{est}}=8$) & 3-blk Rondo ($K=2$) & \textbf{204.4} ($1.23\times$) & 37.4 ($2.50\times$)  & 166.9 & \textbf{513.0} ($1.07\times$) & 37.0 ($2.59\times$)  & 475.9 \\
GPU BF16 ($n_{\mathrm{est}}=8$) & 3-blk Ctrl ($K=1$)  & 185.4 ($1.35\times$) & 22.8 ($4.10\times$)  & 162.6 & 494.4 ($1.11\times$) & 22.9 ($4.18\times$)  & 471.5 \\
\bottomrule
\end{tabular}%
}
\end{table}

\begin{table}[htbp]
\centering
\caption{Inference-only Shared KV-Cache ablation on $4\times$ 3-block TabICLv2 (\newblue{$8\mathrm{K}$-step} checkpoint, 12 OpenML dev datasets, \revblue{CPU FP32, $n_{\mathrm{est}}=8$, $80/20$ split, max $5{,}000$ rows, seeds $\{0, 1\}$}) and measured CPU ICL-predictor wall-clock latency (80/20 split: $N_{\mathrm{train}}=4{,}000, N_{\mathrm{test}}=1{,}000$; 4 CPU threads, median of 10 runs).}
\label{tab:shared_kv}
\resizebox{\linewidth}{!}{%
\begin{tabular}{lrrrrrrr}
\toprule
Configuration & Acc & AUC & Log-Loss & ECE-15 & KV@5K (MiB) & CPU FP32 (ms) & CPU INT8 (ms) \\
\midrule
3-Block Control ($K=1$, 3-layer floor) & 0.8773 & 0.9109 & 0.2687 & 0.0476 & \textbf{29.30} & \textbf{425.33} & \textbf{393.40} \\
Standard 3-Block Rondo ($K=2$)         & 0.8821 & \textbf{0.9132} & 0.2620 & 0.0472 & 39.06 & 568.77 & 531.94 \\
Shared-KV 3-Block ($K=2$, $k_f=0$)     & 0.8746 & 0.9119 & 0.2723 & 0.0484 & \textbf{29.30} & 453.66 & 427.71 \\
Standard 3-Block Rondo ($K=3$)         & \textbf{0.8840} & 0.9131 & \textbf{0.2562} & \textbf{0.0448} & 48.83 & 714.67 & 669.35 \\
Shared-KV 3-Block ($K=3$, $k_f=1$)     & 0.8832 & 0.9131 & 0.2614 & 0.0481 & 39.06 & 586.86 & 549.42 \\
Shared-KV 3-Block ($K=3$, $k_f=0$)     & 0.8741 & 0.9113 & 0.2758 & 0.0486 & \textbf{29.30} & 477.91 & 447.08 \\
\bottomrule
\end{tabular}%
}
\end{table}

\begin{figure}[htbp]
\centering
\includegraphics[width=0.96\textwidth]{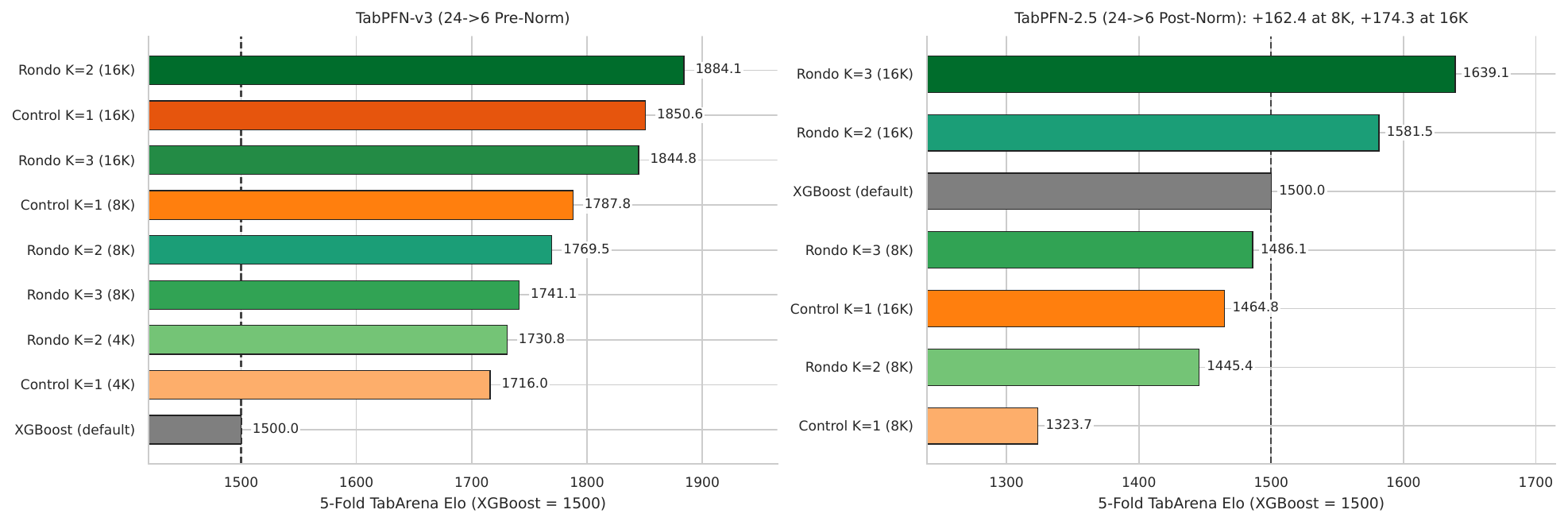}
\caption{Cross-architecture 5-fold TabArena-v0.1 Elo under $4\times$ compression ($24 \to 6$ blocks) for decoupled TabPFN-v3 (left) and interleaved TabPFN-2.5 (right).}
\label{fig:tabpfn_4k_cache}
\end{figure}

\paragraph{Architectural Contrast on TabPFN.}
Figure~\ref{fig:tabpfn_4k_cache} contrasts the two 24-layer TabPFN generations under $4\times$ compression in per-backbone 5-fold budget tournaments, complementing the global \newblue{$8\text{K}$-step} results in Table~\ref{tab:tabarena}: decoupled pre-norm \textbf{TabPFN-v3} retains a high absolute ceiling, whereas interleaved post-norm \textbf{TabPFN-2.5} drops steeply under non-looped pruning before recovering steadily through recurrence at $8\text{K}$ and $16\text{K}$ steps.

\begin{table}[htbp]
\centering
\caption{12 OpenML development datasets used for curriculum distillation validation and Shared KV-Cache / quantization probes ($^*$also appears in TabArena-v0.1).}
\label{tab:dev_datasets}
\begin{tabular}{rlrlrl}
\toprule
ID & Dataset & ID & Dataset & ID & Dataset \\
\midrule
31   & \texttt{credit-g}$^*$    & 1461 & \texttt{bank-marketing}$^*$      & 1489 & \texttt{phoneme} \\
37   & \texttt{diabetes}$^*$    & 1462 & \texttt{banknote-authentication} & 1494 & \texttt{qsar-biodeg}$^*$ \\
44   & \texttt{spambase}        & 1464 & \texttt{blood-transfusion}$^*$   & 1510 & \texttt{wdbc} \\
50   & \texttt{tic-tac-toe}     & 1480 & \texttt{ilpd}                    & 40994 & \texttt{climate-crashes} \\
\bottomrule
\end{tabular}
\end{table}

\FloatBarrier
\section{Reproducibility and Compute Environment}
\label{app:reproducibility}

\paragraph{Folded Topologies and Hyperparameters.}
Table~\ref{tab:repro_configs} summarizes the exact 1-indexed retained blocks, whole-model parameter counts, optimization rates, batching, and initial gate damping across all four model families.
\newblue{All models within a family share identical hyperparameters across every step budget ($2\text{K}$--$16\text{K}$ steps). Across families, initial damping $\alpha_0$ is set to $1/3$ for 12-layer TabICLv2 (matching its shorter core) and $0.5$ for the deeper 24-layer backbones (TabPFN-v3, TabPFN-2.5, TabFM); the 24-layer TabPFN checkpoints use a slightly lower block learning rate ($3\times 10^{-5}$) and gentler hidden-state weight ($\lambda_{\text{hid}}=0.05$) with faster gate adaptation ($10^{-3}$) to stabilize interleaved post-norm distillation, while $1.64\text{B}$ TabFM retains TabICLv2's learning rates with $1\times 4$ micro-batching to fit on a single A100 GPU.}
All synthetic-pool distillation runs execute on NVIDIA A100 GPUs in BF16 mixed precision using AdamW with cosine decay and strictly frozen teachers.
Batched training uses boolean train-row padding masks (verified to match $B=1$ logits within $7.15\times 10^{-7}$ on TabICLv2 and $2.38\times 10^{-7}$ on TabPFN-v3).

\begin{table}[htbp]
\centering
\caption{\revblue{Summary of folded architectures, distillation hyperparameters across all step budgets (\newblue{$2\mathrm{K}$--$16\mathrm{K}$ steps}), and learned \texttt{PreCodaGain} ($g$) means and $\|g\|_2$ norms. Layer indices are 1-indexed ($L_1$--$L_N$); parameters report folded vs.\ full whole-model counts.}}
\label{tab:repro_configs}
\resizebox{\linewidth}{!}{%
\begin{tabular}{llllrrrrr}
\toprule
Backbone & Comp. & Retained Layers ($\mathcal{P} + \mathcal{L} + \mathcal{C}$) & Params (Fold / Full) & $\mathrm{lr}_{\mathrm{blk}}$ / $\mathrm{lr}_{\mathrm{gate}}$ & $B \times \text{Acc}$ & $\lambda_{\mathrm{hid}}$ & $\alpha_0$ & Learned $g$ ($\|g\|_2$) \\
\midrule
TabICLv2 5-blk   & $2.4\times$ & $[L_1] + [L_4, L_6, L_7] + [L_{12}]$       & 12.5M / 27.6M & $5\times 10^{-5}$ / $3\times 10^{-4}$ & $8 \times 8$  & 0.10 & $1/3$ & $0.989 \pm 0.025$ (22.38) \\
TabICLv2 3-blk   & $4.0\times$ & $[L_1] + [L_6] + [L_{12}]$                 &  8.2M / 27.6M & $5\times 10^{-5}$ / $3\times 10^{-4}$ & $8 \times 8$  & 0.10 & $1/3$ & $0.988 \pm 0.025$ (22.35) \\
TabPFN-v3 6-blk  & $4.0\times$ & $[L_1] + [L_6, L_{11}, L_{16}] + [L_{23}, L_{24}]$ & 14.6M / 53.1M & $3\times 10^{-5}$ / $10^{-3}$         & $4 \times 16$ & 0.05 & $0.5$ & $0.933 \pm 0.051$ (21.14) \\
TabPFN-v3 5-blk  & $4.8\times$ & $[L_1] + [L_8, L_{16}] + [L_{23}, L_{24}]$ & 12.5M / 53.1M & $3\times 10^{-5}$ / $10^{-3}$         & $4 \times 16$ & 0.05 & $0.5$ & $0.930 \pm 0.049$ (21.07) \\
TabPFN-2.5 6-blk & $4.0\times$ & $[L_1] + [L_6, L_{11}, L_{16}] + [L_{23}, L_{24}]$ &  2.8M / 10.9M & $3\times 10^{-5}$ / $10^{-3}$         & $4 \times 16$ & 0.05 & $0.5$ & $0.995 \pm 0.081$ (13.83) \\
TabFM 6-blk      & $4.0\times$ & $[L_1] + [L_7, L_{12}, L_{17}] + [L_{23}, L_{24}]$ & 431M / 1.64B  & $5\times 10^{-5}$ / $3\times 10^{-4}$ & $1 \times 4$  & 0.10 & $0.5$ & $1.000 \pm 0.000$ (45.26) \\
\bottomrule
\end{tabular}%
}
\end{table}

\paragraph{\revblue{Synthetic Prior Pool and Objective.}}
\revblue{Each backbone uses a dedicated $16{,}000$-task sharded pool (32 shards of 500 teacher-filtered tasks, drawn 50/50 from a clean MLP-SCM generator and TabICL's open-source \texttt{PriorDataset} of tree, graph, and MLP SCMs), with disjoint seeds $1042$--$1057$ for Stage~A (first $75\%$ of steps) and $11042$--$11057$ for Stage~B (final $25\%$; e.g., starting at step $6{,}000$ for \newblue{$8\text{K}$ steps} and $12{,}000$ for \newblue{$16\text{K}$ steps}).
Students minimize active-class-masked KL divergence ($\tau = 2.0$, $C \le 10$) plus pre-readout hidden-state MSE:}
\begin{equation}
\revblue{\mathcal{L} = \tau^2 \operatorname{KL}\!\big(\sigma(z_T / \tau) \parallel \sigma(z_S / \tau)\big) + \lambda_{\mathrm{hid}} \|h_S - h_T\|_2^2.}
\end{equation}
\revblue{\newblue{Shared sinusoidal step gating} encodes loop step $k$ via $\phi(k) = [\sin(k\,\omega), \cos(k\,\omega)] \in \mathbb{R}^{32}$ with $\omega_j = 10000^{-2j/32}$ ($j = 0, \dots, 15$). At initialization, $W_\alpha = 0$, the gate bias is set to $\alpha_0$ (Table~\ref{tab:repro_configs}), and \texttt{PreCodaGain} is initialized to $g = \mathbf{1}_d$.}

\paragraph{\revblue{Evaluation and Hardware Timing Protocol.}}
TabArena-v0.1 evaluation uses $n_{\text{est}}=8$ batched ensemble inference with automatic chunk fallback ($8 \to 4 \to 1 \to \text{CPU}$) on memory-intensive datasets.
Global Bradley-Terry Elo ratings are anchored at $\text{XGBoost (default)}=1500.0$ (200 bootstrap resamples in Appendix Table~\ref{tab:tabarena_elo}; 2,000 paired bootstrap resamples and two-sided Wilcoxon tests in Appendix Table~\ref{tab:paired_stats}).
\revblue{Speed benchmarks use Dynamic INT8 and FP32 on CPU (4 threads in Tables~\ref{tab:quantization} and~\ref{tab:e2e_latency}; 12-thread AMD EPYC 9655 in Figure~\ref{fig:row_scaling}) and BF16 on GPU (NVIDIA A100 in Table~\ref{tab:quantization} and Figure~\ref{fig:row_scaling}; RTX~3060 in Table~\ref{tab:e2e_latency}).}

\FloatBarrier
\section{Per-Dataset TabArena-v0.1 Results}
\label{app:tabarena_per_dataset}

Tables~\ref{tab:tabarena_per_dataset_tabiclv2},~\ref{tab:tabarena_per_dataset_tabpfn_v3},~\ref{tab:tabarena_per_dataset_tabpfn_v25}, and~\ref{tab:tabarena_per_dataset_tabfm} report per-dataset 5-fold TabArena-v0.1 metrics across all 38 classification tasks (\newblue{190 folds}) for $4\times$-compressed TabICLv2, TabPFN-v3, TabPFN-2.5, and TabFM.

\begin{table}[htbp]
\centering
\caption{Per-dataset 5-fold TabArena-v0.1 results across all 38 classification tasks for $4\times$-pruned 3-block TabICLv2 with Shared Sinusoidal Step Gating (matched 8K steps, $n_{\text{est}}=8$, $n=190/190$) and 12L Teacher (INT8, $n=190/190$). Elo is fit within this table, not the global tournament.}
\label{tab:tabarena_per_dataset_tabiclv2}
\resizebox{\linewidth}{!}{%
\begin{tabular}{llrrrrrrr}
\toprule
Dataset & Metric & 12L Teacher (INT8) & 3L Rondo ($K=2$) & 3L Rondo ($K=3$) & 3L Rondo ($K=4$) & 3L Ctrl ($K=1$) & XGBoost & Random Forest \\
\midrule
APSFailure & AUC $\uparrow$ & 0.9940 & 0.9910 & 0.9914 & \textbf{0.9916} & 0.9907 & 0.9865 & 0.9869 \\
Amazon\_employee\_access & AUC $\uparrow$ & 0.8580 & 0.7825 & 0.7852 & 0.7876 & \textbf{0.7883} & 0.8239 & 0.8400 \\
Bank\_Customer\_Churn & AUC $\uparrow$ & 0.8728 & 0.8629 & 0.8632 & \textbf{0.8634} & 0.8629 & 0.8454 & 0.8527 \\
Bioresponse & AUC $\uparrow$ & 0.8686 & 0.7444 & \textbf{0.7453} & 0.7443 & 0.7437 & 0.8775 & 0.8751 \\
Diabetes130US & AUC $\uparrow$ & 0.6680 & 0.5979 & 0.5954 & 0.5928 & \textbf{0.6044} & 0.6425 & 0.6263 \\
E-CommereShippingData & AUC $\uparrow$ & 0.7459 & 0.7397 & 0.7386 & 0.7390 & \textbf{0.7418} & 0.7391 & 0.7435 \\
Fitness\_Club & AUC $\uparrow$ & 0.8213 & \textbf{0.8213} & 0.8208 & 0.8205 & 0.8206 & 0.7613 & 0.7833 \\
GiveMeSomeCredit & AUC $\uparrow$ & 0.8673 & 0.8609 & 0.8595 & 0.8582 & \textbf{0.8614} & 0.8562 & 0.8404 \\
HR\_Analytics\_Job\_Change\_of\_Data\_Scientists & AUC $\uparrow$ & 0.8064 & \textbf{0.8012} & 0.8007 & 0.7992 & 0.8011 & 0.7868 & 0.7866 \\
Is-this-a-good-customer & AUC $\uparrow$ & 0.7469 & \textbf{0.7442} & 0.7440 & 0.7429 & 0.7423 & 0.6733 & 0.7188 \\
MIC & LL $\downarrow$ & 0.4350 & 0.4554 & 0.4625 & 0.4720 & \textbf{0.4524} & 0.6215 & 0.5961 \\
Marketing\_Campaign & AUC $\uparrow$ & 0.9218 & 0.9135 & 0.9126 & 0.9115 & \textbf{0.9139} & 0.8868 & 0.8736 \\
NATICUSdroid & AUC $\uparrow$ & 0.9881 & 0.9774 & 0.9769 & 0.9763 & \textbf{0.9789} & 0.9845 & 0.9754 \\
SDSS17 & LL $\downarrow$ & 0.0715 & 0.0934 & \textbf{0.0925} & 0.0930 & 0.0984 & 0.0783 & 0.0937 \\
anneal & LL $\downarrow$ & 0.0143 & 0.0454 & 0.0481 & 0.0516 & \textbf{0.0450} & 0.0351 & 0.0381 \\
bank-marketing & AUC $\uparrow$ & 0.7656 & 0.7516 & 0.7469 & 0.7439 & \textbf{0.7558} & 0.7460 & 0.7230 \\
blood-transfusion-service-center & AUC $\uparrow$ & 0.7518 & \textbf{0.7495} & 0.7492 & 0.7490 & 0.7476 & 0.6759 & 0.6694 \\
churn & AUC $\uparrow$ & 0.9360 & 0.9231 & \textbf{0.9235} & 0.9235 & 0.9233 & 0.9208 & 0.9153 \\
coil2000\_insurance\_policies & AUC $\uparrow$ & 0.7770 & 0.7583 & 0.7548 & 0.7518 & \textbf{0.7594} & 0.7196 & 0.6949 \\
credit-g & AUC $\uparrow$ & 0.7976 & 0.7892 & 0.7893 & 0.7876 & \textbf{0.7909} & 0.7727 & 0.7771 \\
credit\_card\_clients\_default & AUC $\uparrow$ & 0.7911 & \textbf{0.7833} & 0.7829 & 0.7826 & 0.7795 & 0.7653 & 0.7620 \\
customer\_satisfaction\_in\_airline & AUC $\uparrow$ & 0.9953 & 0.9888 & 0.9895 & \textbf{0.9898} & 0.9870 & 0.9936 & 0.9926 \\
diabetes & AUC $\uparrow$ & 0.8334 & 0.8271 & \textbf{0.8272} & 0.8272 & 0.8236 & 0.7868 & 0.8230 \\
hazelnut-spread-contaminant-detection & AUC $\uparrow$ & 0.9962 & 0.9884 & 0.9891 & \textbf{0.9892} & 0.9865 & 0.9765 & 0.9587 \\
heloc & AUC $\uparrow$ & 0.8025 & \textbf{0.7936} & 0.7919 & 0.7898 & 0.7936 & 0.7765 & 0.7895 \\
hiva\_agnostic & LL $\downarrow$ & 0.2090 & \textbf{0.1766} & 0.1782 & 0.1784 & 0.1789 & 0.2843 & 0.3550 \\
in\_vehicle\_coupon\_recommendation & AUC $\uparrow$ & 0.8530 & 0.8119 & 0.8143 & \textbf{0.8146} & 0.8089 & 0.8323 & 0.8167 \\
jm1 & AUC $\uparrow$ & 0.7832 & 0.7411 & 0.7420 & \textbf{0.7438} & 0.7418 & 0.7210 & 0.7520 \\
kddcup09\_appetency & AUC $\uparrow$ & 0.8264 & 0.7758 & 0.7715 & 0.7664 & \textbf{0.8020} & 0.7691 & 0.7035 \\
maternal\_health\_risk & LL $\downarrow$ & 0.3298 & 0.4726 & 0.4711 & \textbf{0.4707} & 0.4897 & 0.4073 & 0.4518 \\
online\_shoppers\_intention & AUC $\uparrow$ & 0.9374 & \textbf{0.9311} & 0.9311 & 0.9310 & 0.9305 & 0.9216 & 0.9249 \\
polish\_companies\_bankruptcy & AUC $\uparrow$ & 0.9827 & 0.9352 & 0.9387 & \textbf{0.9400} & 0.9286 & 0.9566 & 0.9285 \\
qsar-biodeg & AUC $\uparrow$ & 0.9445 & \textbf{0.9325} & 0.9306 & 0.9296 & 0.9320 & 0.9224 & 0.9316 \\
seismic-bumps & AUC $\uparrow$ & 0.7906 & \textbf{0.7855} & 0.7787 & 0.7732 & 0.7852 & 0.7448 & 0.7388 \\
splice & LL $\downarrow$ & 0.0951 & \textbf{0.0977} & 0.0981 & 0.0983 & 0.0987 & 0.1321 & 0.3068 \\
students\_dropout\_and\_academic\_success & LL $\downarrow$ & 0.5270 & 0.5606 & 0.5606 & 0.5611 & \textbf{0.5588} & 0.6466 & 0.5944 \\
taiwanese\_bankruptcy\_prediction & AUC $\uparrow$ & 0.9504 & 0.9445 & 0.9447 & \textbf{0.9450} & 0.9433 & 0.9395 & 0.9283 \\
website\_phishing & LL $\downarrow$ & 0.2166 & \textbf{0.2717} & 0.2719 & 0.2729 & 0.2762 & 0.3244 & 0.3527 \\
\midrule
\textbf{Mean Rank} & & 1.16 & 3.63 & 3.87 & 4.42 & 4.16 & 5.18 & 5.58 \\
\textbf{Anchored Elo} & & 2232.8 & 1691.5 & 1661.6 & 1594.2 & 1626.1 & 1500.0 & 1447.2 \\
\bottomrule
\end{tabular}%
}
\end{table}

\begin{table}[htbp]
\centering
\caption{Per-dataset 5-fold TabArena-v0.1 results across all 38 classification tasks for TabPFN-v3 with Shared Sinusoidal Step Gating ($4\times$ 6-block and $4.8\times$ 5-block at matched 8K steps, $n_{\text{est}}=8$, $n=190/190$). Elo is fit within this table, not the global tournament.}
\label{tab:tabarena_per_dataset_tabpfn_v3}
\resizebox{\linewidth}{!}{%
\begin{tabular}{llrrrrrrr}
\toprule
Dataset & Metric & 6L Rondo ($K=2$) & 6L Rondo ($K=3$) & 6L Ctrl ($K=1$) & 5L Rondo ($K=3$) & 5L Ctrl ($K=1$) & XGBoost & Random Forest \\
\midrule
APSFailure & AUC $\uparrow$ & \textbf{0.9890} & 0.9888 & 0.9886 & 0.9884 & 0.9859 & 0.9865 & 0.9869 \\
Amazon\_employee\_access & AUC $\uparrow$ & 0.8109 & 0.8122 & 0.8025 & \textbf{0.8192} & 0.6873 & 0.8239 & 0.8400 \\
Bank\_Customer\_Churn & AUC $\uparrow$ & 0.8674 & \textbf{0.8675} & 0.8673 & 0.8673 & 0.8548 & 0.8454 & 0.8527 \\
Bioresponse & AUC $\uparrow$ & 0.8631 & 0.8611 & \textbf{0.8755} & 0.8591 & 0.8119 & 0.8775 & 0.8751 \\
Diabetes130US & AUC $\uparrow$ & 0.6439 & 0.6256 & \textbf{0.6526} & 0.6495 & 0.6261 & 0.6425 & 0.6263 \\
E-CommereShippingData & AUC $\uparrow$ & 0.7460 & 0.7458 & \textbf{0.7466} & 0.7448 & 0.7444 & 0.7391 & 0.7435 \\
Fitness\_Club & AUC $\uparrow$ & \textbf{0.8213} & 0.8213 & 0.8209 & 0.8212 & 0.8200 & 0.7613 & 0.7833 \\
GiveMeSomeCredit & AUC $\uparrow$ & 0.8654 & 0.8648 & \textbf{0.8660} & 0.8658 & 0.8553 & 0.8562 & 0.8404 \\
HR\_Analytics\_Job\_Change\_of\_Data\_Scientists & AUC $\uparrow$ & 0.8012 & 0.8011 & \textbf{0.8022} & 0.8018 & 0.7926 & 0.7868 & 0.7866 \\
Is-this-a-good-customer & AUC $\uparrow$ & \textbf{0.7486} & 0.7484 & 0.7474 & 0.7474 & 0.7468 & 0.6733 & 0.7188 \\
MIC & LL $\downarrow$ & 0.4446 & 0.4444 & \textbf{0.4431} & 0.4514 & 0.4843 & 0.6215 & 0.5961 \\
Marketing\_Campaign & AUC $\uparrow$ & 0.9142 & \textbf{0.9149} & 0.9139 & 0.9138 & 0.8969 & 0.8868 & 0.8736 \\
NATICUSdroid & AUC $\uparrow$ & 0.9856 & \textbf{0.9857} & 0.9854 & 0.9848 & 0.9784 & 0.9845 & 0.9754 \\
SDSS17 & LL $\downarrow$ & 0.0900 & \textbf{0.0882} & 0.0937 & 0.0915 & 0.1084 & 0.0783 & 0.0937 \\
anneal & LL $\downarrow$ & 0.0411 & \textbf{0.0392} & 0.0451 & 0.0542 & 0.1488 & 0.0351 & 0.0381 \\
bank-marketing & AUC $\uparrow$ & 0.7584 & 0.7566 & \textbf{0.7612} & 0.7610 & 0.7346 & 0.7460 & 0.7230 \\
blood-transfusion-service-center & AUC $\uparrow$ & 0.7460 & 0.7456 & \textbf{0.7474} & 0.7474 & 0.7440 & 0.6759 & 0.6694 \\
churn & AUC $\uparrow$ & 0.9253 & \textbf{0.9256} & 0.9248 & 0.9246 & 0.9060 & 0.9208 & 0.9153 \\
coil2000\_insurance\_policies & AUC $\uparrow$ & 0.7605 & 0.7599 & \textbf{0.7671} & 0.7664 & 0.7461 & 0.7196 & 0.6949 \\
credit-g & AUC $\uparrow$ & 0.7968 & 0.7967 & \textbf{0.7985} & 0.7981 & 0.7861 & 0.7727 & 0.7771 \\
credit\_card\_clients\_default & AUC $\uparrow$ & 0.7819 & 0.7802 & \textbf{0.7835} & 0.7829 & 0.7641 & 0.7653 & 0.7620 \\
customer\_satisfaction\_in\_airline & AUC $\uparrow$ & 0.9888 & 0.9885 & \textbf{0.9902} & 0.9881 & 0.9733 & 0.9936 & 0.9926 \\
diabetes & AUC $\uparrow$ & \textbf{0.8347} & 0.8347 & 0.8343 & 0.8339 & 0.8239 & 0.7868 & 0.8230 \\
hazelnut-spread-contaminant-detection & AUC $\uparrow$ & 0.9862 & \textbf{0.9865} & 0.9838 & 0.9861 & 0.9609 & 0.9765 & 0.9587 \\
heloc & AUC $\uparrow$ & 0.7950 & 0.7946 & 0.7974 & \textbf{0.7979} & 0.7915 & 0.7765 & 0.7895 \\
hiva\_agnostic & LL $\downarrow$ & 0.1756 & 0.1754 & 0.1755 & 0.1756 & \textbf{0.1750} & 0.2843 & 0.3550 \\
in\_vehicle\_coupon\_recommendation & AUC $\uparrow$ & 0.8071 & 0.8064 & \textbf{0.8103} & 0.7984 & 0.7435 & 0.8323 & 0.8167 \\
jm1 & AUC $\uparrow$ & \textbf{0.7478} & 0.7476 & 0.7436 & 0.7467 & 0.6983 & 0.7210 & 0.7520 \\
kddcup09\_appetency & AUC $\uparrow$ & 0.7981 & 0.7924 & \textbf{0.8008} & 0.7978 & 0.7474 & 0.7691 & 0.7035 \\
maternal\_health\_risk & LL $\downarrow$ & \textbf{0.4555} & 0.4589 & 0.4697 & 0.4827 & 0.5711 & 0.4073 & 0.4518 \\
online\_shoppers\_intention & AUC $\uparrow$ & 0.9341 & 0.9343 & 0.9341 & \textbf{0.9345} & 0.9257 & 0.9216 & 0.9249 \\
polish\_companies\_bankruptcy & AUC $\uparrow$ & 0.9386 & \textbf{0.9402} & 0.9342 & 0.9375 & 0.9056 & 0.9566 & 0.9285 \\
qsar-biodeg & AUC $\uparrow$ & \textbf{0.9408} & 0.9405 & 0.9399 & 0.9402 & 0.9261 & 0.9224 & 0.9316 \\
seismic-bumps & AUC $\uparrow$ & 0.7878 & 0.7879 & \textbf{0.7885} & 0.7884 & 0.7763 & 0.7448 & 0.7388 \\
splice & LL $\downarrow$ & 0.1051 & 0.1055 & \textbf{0.1040} & 0.1071 & 0.1321 & 0.1321 & 0.3068 \\
students\_dropout\_and\_academic\_success & LL $\downarrow$ & 0.5472 & \textbf{0.5461} & 0.5501 & 0.5520 & 0.5910 & 0.6466 & 0.5944 \\
taiwanese\_bankruptcy\_prediction & AUC $\uparrow$ & 0.9484 & \textbf{0.9486} & 0.9479 & 0.9476 & 0.9395 & 0.9395 & 0.9283 \\
website\_phishing & LL $\downarrow$ & 0.2649 & \textbf{0.2639} & 0.2719 & 0.2737 & 0.3685 & 0.3244 & 0.3527 \\
\midrule
\textbf{Mean Rank} & & 2.66 & 2.87 & 2.74 & 3.47 & 5.76 & 4.97 & 5.53 \\
\textbf{Anchored Elo} & & 1789.4 & 1761.6 & 1778.9 & 1685.7 & 1388.4 & 1500.0 & 1424.0 \\
\bottomrule
\end{tabular}%
}
\end{table}

\begin{table}[htbp]
\centering
\caption{Per-dataset 5-fold TabArena-v0.1 results across all 38 classification tasks for $4\times$-compressed TabPFN-2.5 with Shared Sinusoidal Step Gating (matched 8K steps, $n_{\text{est}}=8$, $n=190/190$). Elo is fit within this table, not the global tournament.}
\label{tab:tabarena_per_dataset_tabpfn_v25}
\resizebox{\linewidth}{!}{%
\begin{tabular}{llrrrrr}
\toprule
Dataset & Metric & Rondo ($K=2$, 8K) & Rondo ($K=3$, 8K) & Ctrl ($K=1$, 8K) & XGBoost & Random Forest \\
\midrule
APSFailure & AUC $\uparrow$ & \textbf{0.9825} & 0.9817 & 0.9800 & 0.9865 & 0.9869 \\
Amazon\_employee\_access & AUC $\uparrow$ & 0.6316 & \textbf{0.6379} & 0.5933 & 0.8239 & 0.8400 \\
Bank\_Customer\_Churn & AUC $\uparrow$ & 0.8538 & \textbf{0.8540} & 0.8457 & 0.8454 & 0.8527 \\
Bioresponse & AUC $\uparrow$ & \textbf{0.7537} & 0.7369 & 0.7308 & 0.8775 & 0.8751 \\
Diabetes130US & AUC $\uparrow$ & \textbf{0.5783} & 0.5667 & 0.5653 & 0.6425 & 0.6263 \\
E-CommereShippingData & AUC $\uparrow$ & 0.7340 & \textbf{0.7374} & 0.7329 & 0.7391 & 0.7435 \\
Fitness\_Club & AUC $\uparrow$ & \textbf{0.8218} & 0.8208 & 0.8207 & 0.7613 & 0.7833 \\
GiveMeSomeCredit & AUC $\uparrow$ & 0.8588 & \textbf{0.8594} & 0.7553 & 0.8562 & 0.8404 \\
HR\_Analytics\_Job\_Change\_of\_Data\_Scientists & AUC $\uparrow$ & \textbf{0.7885} & 0.7880 & 0.7851 & 0.7868 & 0.7866 \\
Is-this-a-good-customer & AUC $\uparrow$ & 0.7326 & 0.7331 & \textbf{0.7361} & 0.6733 & 0.7188 \\
MIC & LL $\downarrow$ & 0.4890 & 0.4909 & \textbf{0.4816} & 0.6215 & 0.5961 \\
Marketing\_Campaign & AUC $\uparrow$ & 0.8904 & \textbf{0.8913} & 0.8891 & 0.8868 & 0.8736 \\
NATICUSdroid & AUC $\uparrow$ & 0.9807 & \textbf{0.9808} & 0.9795 & 0.9845 & 0.9754 \\
SDSS17 & LL $\downarrow$ & 0.1955 & \textbf{0.1800} & 0.2382 & 0.0783 & 0.0937 \\
anneal & LL $\downarrow$ & 0.1545 & \textbf{0.1441} & 0.1515 & 0.0351 & 0.0381 \\
bank-marketing & AUC $\uparrow$ & 0.7373 & \textbf{0.7509} & 0.7422 & 0.7460 & 0.7230 \\
blood-transfusion-service-center & AUC $\uparrow$ & \textbf{0.7494} & 0.7465 & 0.7470 & 0.6759 & 0.6694 \\
churn & AUC $\uparrow$ & \textbf{0.8907} & 0.8907 & 0.8888 & 0.9208 & 0.9153 \\
coil2000\_insurance\_policies & AUC $\uparrow$ & 0.7164 & \textbf{0.7223} & 0.6982 & 0.7196 & 0.6949 \\
credit-g & AUC $\uparrow$ & 0.7671 & 0.7643 & \textbf{0.7709} & 0.7727 & 0.7771 \\
credit\_card\_clients\_default & AUC $\uparrow$ & \textbf{0.7730} & 0.7714 & 0.7638 & 0.7653 & 0.7620 \\
customer\_satisfaction\_in\_airline & AUC $\uparrow$ & 0.9379 & 0.9358 & \textbf{0.9420} & 0.9936 & 0.9926 \\
diabetes & AUC $\uparrow$ & 0.8346 & 0.8355 & \textbf{0.8358} & 0.7868 & 0.8230 \\
hazelnut-spread-contaminant-detection & AUC $\uparrow$ & 0.9544 & \textbf{0.9560} & 0.9391 & 0.9765 & 0.9587 \\
heloc & AUC $\uparrow$ & \textbf{0.7936} & 0.7936 & 0.7905 & 0.7765 & 0.7895 \\
hiva\_agnostic & LL $\downarrow$ & 0.3391 & 0.3528 & \textbf{0.3173} & 0.2843 & 0.3550 \\
in\_vehicle\_coupon\_recommendation & AUC $\uparrow$ & 0.6971 & 0.6974 & \textbf{0.7024} & 0.8323 & 0.8167 \\
jm1 & AUC $\uparrow$ & 0.7160 & 0.7164 & \textbf{0.7188} & 0.7210 & 0.7520 \\
kddcup09\_appetency & AUC $\uparrow$ & 0.7164 & \textbf{0.7284} & 0.6835 & 0.7691 & 0.7035 \\
maternal\_health\_risk & LL $\downarrow$ & 0.6237 & 0.6212 & \textbf{0.6210} & 0.4073 & 0.4518 \\
online\_shoppers\_intention & AUC $\uparrow$ & 0.9071 & \textbf{0.9084} & 0.9009 & 0.9216 & 0.9249 \\
polish\_companies\_bankruptcy & AUC $\uparrow$ & 0.8631 & \textbf{0.8719} & 0.8615 & 0.9566 & 0.9285 \\
qsar-biodeg & AUC $\uparrow$ & 0.9282 & \textbf{0.9284} & 0.9034 & 0.9224 & 0.9316 \\
seismic-bumps & AUC $\uparrow$ & 0.7786 & 0.7781 & \textbf{0.7797} & 0.7448 & 0.7388 \\
splice & LL $\downarrow$ & 0.2787 & \textbf{0.2742} & 0.2812 & 0.1321 & 0.3068 \\
students\_dropout\_and\_academic\_success & LL $\downarrow$ & 0.5896 & \textbf{0.5749} & 0.6097 & 0.6466 & 0.5944 \\
taiwanese\_bankruptcy\_prediction & AUC $\uparrow$ & 0.9398 & \textbf{0.9415} & 0.9331 & 0.9395 & 0.9283 \\
website\_phishing & LL $\downarrow$ & \textbf{0.3355} & 0.3369 & 0.3363 & 0.3244 & 0.3527 \\
\midrule
\textbf{Mean Rank} & & 2.97 & 2.71 & 3.68 & 2.47 & 3.16 \\
\textbf{Anchored Elo} & & 1427.4 & 1465.2 & 1323.1 & 1500.0 & 1401.0 \\
\bottomrule
\end{tabular}%
}
\end{table}

\begin{table}[htbp]
\centering
\caption{Per-dataset 5-fold TabArena-v0.1 results across all 38 classification tasks for $4\times$-compressed TabFM ($1.64\text{B}\to 431\text{M}$) at the matched 8K-step budget ($n_{\text{est}}=8$, $n=190/190$). Elo is fit within this table, not the global tournament.}
\label{tab:tabarena_per_dataset_tabfm}
\resizebox{\linewidth}{!}{%
\begin{tabular}{llrrrrr}
\toprule
Dataset & Metric & TabFM Rondo ($K=3$, 8K) & TabFM Rondo ($K=2$, 8K) & TabFM Ctrl ($K=1$, 8K) & XGBoost & Random Forest \\
\midrule
APSFailure & AUC $\uparrow$ & \textbf{0.9896} & 0.9890 & 0.9878 & 0.9865 & 0.9869 \\
Amazon\_employee\_access & AUC $\uparrow$ & 0.7462 & 0.7417 & \textbf{0.7535} & 0.8239 & 0.8400 \\
Bank\_Customer\_Churn & AUC $\uparrow$ & 0.8621 & \textbf{0.8622} & 0.8612 & 0.8454 & 0.8527 \\
Bioresponse & AUC $\uparrow$ & \textbf{0.8787} & 0.8780 & 0.8691 & 0.8775 & 0.8751 \\
Diabetes130US & AUC $\uparrow$ & 0.6317 & 0.6320 & \textbf{0.6339} & 0.6425 & 0.6263 \\
E-CommereShippingData & AUC $\uparrow$ & 0.7462 & 0.7462 & \textbf{0.7471} & 0.7391 & 0.7435 \\
Fitness\_Club & AUC $\uparrow$ & 0.8203 & \textbf{0.8205} & 0.8202 & 0.7613 & 0.7833 \\
GiveMeSomeCredit & AUC $\uparrow$ & \textbf{0.8617} & 0.8616 & 0.8590 & 0.8562 & 0.8404 \\
HR\_Analytics\_Job\_Change\_of\_Data\_Scientists & AUC $\uparrow$ & 0.8003 & 0.8004 & \textbf{0.8004} & 0.7868 & 0.7866 \\
Is-this-a-good-customer & AUC $\uparrow$ & 0.7426 & 0.7430 & \textbf{0.7463} & 0.6733 & 0.7188 \\
MIC & LL $\downarrow$ & 0.4977 & \textbf{0.4858} & 0.4871 & 0.6215 & 0.5961 \\
Marketing\_Campaign & AUC $\uparrow$ & \textbf{0.9145} & 0.9139 & 0.9140 & 0.8868 & 0.8736 \\
NATICUSdroid & AUC $\uparrow$ & \textbf{0.9824} & 0.9822 & 0.9813 & 0.9845 & 0.9754 \\
SDSS17 & LL $\downarrow$ & \textbf{0.1289} & 0.1340 & 0.1847 & 0.0783 & 0.0937 \\
anneal & LL $\downarrow$ & \textbf{0.0711} & 0.0908 & 0.1683 & 0.0351 & 0.0381 \\
bank-marketing & AUC $\uparrow$ & 0.7536 & 0.7527 & \textbf{0.7556} & 0.7460 & 0.7230 \\
blood-transfusion-service-center & AUC $\uparrow$ & 0.7335 & \textbf{0.7354} & 0.7288 & 0.6759 & 0.6694 \\
churn & AUC $\uparrow$ & 0.9176 & 0.9175 & \textbf{0.9181} & 0.9208 & 0.9153 \\
coil2000\_insurance\_policies & AUC $\uparrow$ & 0.7471 & \textbf{0.7474} & 0.7417 & 0.7196 & 0.6949 \\
credit-g & AUC $\uparrow$ & \textbf{0.8020} & 0.8020 & 0.8002 & 0.7727 & 0.7771 \\
credit\_card\_clients\_default & AUC $\uparrow$ & 0.7741 & \textbf{0.7743} & 0.7555 & 0.7653 & 0.7620 \\
customer\_satisfaction\_in\_airline & AUC $\uparrow$ & \textbf{0.9826} & 0.9823 & 0.9811 & 0.9936 & 0.9926 \\
diabetes & AUC $\uparrow$ & 0.8326 & \textbf{0.8330} & 0.8294 & 0.7868 & 0.8230 \\
hazelnut-spread-contaminant-detection & AUC $\uparrow$ & \textbf{0.9842} & 0.9835 & 0.9766 & 0.9765 & 0.9587 \\
heloc & AUC $\uparrow$ & 0.7995 & 0.7935 & \textbf{0.8012} & 0.7765 & 0.7895 \\
hiva\_agnostic & LL $\downarrow$ & 0.1987 & 0.1901 & \textbf{0.1797} & 0.2843 & 0.3550 \\
in\_vehicle\_coupon\_recommendation & AUC $\uparrow$ & 0.8037 & \textbf{0.8038} & 0.7972 & 0.8323 & 0.8167 \\
jm1 & AUC $\uparrow$ & 0.7394 & \textbf{0.7396} & 0.7367 & 0.7210 & 0.7520 \\
kddcup09\_appetency & AUC $\uparrow$ & 0.8186 & 0.8195 & \textbf{0.8208} & 0.7691 & 0.7035 \\
maternal\_health\_risk & LL $\downarrow$ & \textbf{0.5545} & 0.5581 & 0.5939 & 0.4073 & 0.4518 \\
online\_shoppers\_intention & AUC $\uparrow$ & \textbf{0.9287} & 0.9284 & 0.9260 & 0.9216 & 0.9249 \\
polish\_companies\_bankruptcy & AUC $\uparrow$ & \textbf{0.9419} & 0.9399 & 0.9184 & 0.9566 & 0.9285 \\
qsar-biodeg & AUC $\uparrow$ & \textbf{0.9391} & 0.9382 & 0.9356 & 0.9224 & 0.9316 \\
seismic-bumps & AUC $\uparrow$ & 0.7830 & 0.7847 & \textbf{0.7868} & 0.7448 & 0.7388 \\
splice & LL $\downarrow$ & \textbf{0.1256} & 0.1311 & 0.1687 & 0.1321 & 0.3068 \\
students\_dropout\_and\_academic\_success & LL $\downarrow$ & \textbf{0.5622} & 0.5623 & 0.5901 & 0.6466 & 0.5944 \\
taiwanese\_bankruptcy\_prediction & AUC $\uparrow$ & \textbf{0.9443} & 0.9439 & 0.9335 & 0.9395 & 0.9283 \\
website\_phishing & LL $\downarrow$ & \textbf{0.3162} & 0.3183 & 0.3620 & 0.3244 & 0.3527 \\
\midrule
\textbf{Mean Rank} & & 2.16 & 2.37 & 3.05 & 3.45 & 3.97 \\
\textbf{Anchored Elo} & & 1701.0 & 1666.3 & 1560.6 & 1500.0 & 1413.2 \\
\bottomrule
\end{tabular}%
}
\end{table}

\end{document}